\documentclass[]{zgca}

\usepackage{amsmath}
\usepackage{amssymb}
\usepackage{array}
\usepackage{enumitem}
\usepackage{booktabs}
\usepackage{graphicx}
\usepackage{subcaption}
\usepackage{hyperref}
\AtBeginDocument{\providecommand{\doi}{}%
  \renewcommand{\doi}[1]{\href{https://doi.org/#1}{doi: #1}}}
\usepackage{multirow}
\usepackage{colortbl}
\usepackage{tabularx}
\usepackage{xcolor}
\usepackage{wrapfig}
\usepackage{float}
\usepackage{setspace}
\usepackage{needspace}
\usepackage{tcolorbox}
\usepackage{makecell}
\usepackage{adjustbox}
\tcbuselibrary{skins,breakable}
\usetikzlibrary{positioning,arrows.meta,calc}

\newcolumntype{L}[1]{>{\raggedright\arraybackslash}p{#1}}
\newcolumntype{C}[1]{>{\centering\arraybackslash}p{#1}}
\newcolumntype{M}[1]{>{\centering\arraybackslash}m{#1}}
\newcolumntype{Z}{>{\raggedright\arraybackslash}X}

\definecolor{idBestBlue}{HTML}{B7D7EA}
\definecolor{idSecondBlue}{HTML}{D9E8F2}
\definecolor{idSectionGray}{HTML}{F2F3F4}

\definecolor{findingbg}{HTML}{EDF2F8}
\definecolor{findingborder}{HTML}{1B365D}
\newtcolorbox{findingbox}[1]{
  enhanced,
  colback=findingbg,
  colframe=findingborder,
  colbacktitle=findingborder,
  coltitle=white,
  fonttitle=\sffamily\bfseries\small,
  title={#1},
  boxrule=0.8pt,
  arc=3.5pt,
  outer arc=3.5pt,
  left=10pt, right=10pt, top=7pt, bottom=7pt,
  toptitle=4.5pt, bottomtitle=4.5pt,
  before skip=9pt plus 2pt minus 2pt,
  after skip=9pt plus 2pt minus 2pt,
  before upper={\setlength{\parskip}{0pt}\emergencystretch=1.5em},
}

\newtcolorbox{rqbox}{
  enhanced,
  frame hidden,
  colback=findingbg,
  borderline west={3pt}{0pt}{findingborder},
  arc=3pt,
  outer arc=3pt,
  left=12pt, right=12pt, top=4.5pt, bottom=4.5pt,
  before skip=2pt plus 1pt minus 1pt,
  after skip=2pt plus 1pt minus 1pt,
  before upper={\setlength{\parskip}{0pt}\centering\color{findingborder}\sffamily\bfseries},
}

\newcommand{\para}[1]{\noindent\textbf{#1}}
\definecolor{TableBestBlue}{HTML}{B8D7EA}
\definecolor{TableSecondBlue}{HTML}{D8E7F1}
\definecolor{TableGroupBlue}{HTML}{EEF5F8}
\newtcolorbox{casebox}[1]{
  enhanced, breakable,
  colback=TableGroupBlue, colframe=findingborder,
  boxrule=0.6pt, arc=2pt,
  title=\textbf{#1}, fonttitle=\small,
  left=7pt, right=7pt, top=5pt, bottom=5pt,
}

\definecolor{tblOurs}{HTML}{E6EEF8}
\definecolor{tblGroup}{HTML}{DCE5F2}
\definecolor{tblStripe}{HTML}{F7FAFC}
\definecolor{tblNavy}{HTML}{1B365D}
\definecolor{tblMuted}{HTML}{475569}
\definecolor{tblGain}{HTML}{0F766E}
\definecolor{tblLoss}{HTML}{B91C1C}
\definecolor{tblL2}{HTML}{F1F5F9}
\definecolor{tblL3}{HTML}{E2ECF7}
\definecolor{tblL4}{HTML}{CDE0F5}
\definecolor{tblL5}{HTML}{B2CEF0}

\renewcommand{\thead}[1]{{\sffamily\bfseries #1}}
\newcommand{\theadours}[1]{\leavevmode{\color{tblNavy}\sffamily\bfseries #1}}

\newcommand{\tbest}[1]{{\fontfamily{\rmdefault}\bfseries #1}}
\newcommand{\tsecond}[1]{\underline{#1}}
\newcommand{\tmetric}[1]{\hspace{0.65em}#1}

\newcommand{\Rmnum}[1]{\uppercase\expandafter{\romannumeral #1}}
\crefname{section}{Section}{Sections}
\crefname{subsection}{Section}{Sections}
\crefname{subsubsection}{Section}{Sections}
\crefname{figure}{Figure}{Figures}
\crefname{subfigure}{Figure}{Figures}
\crefname{table}{Table}{Tables}
\crefname{subtable}{Table}{Tables}
\crefname{equation}{Equation}{Equations}
\crefname{appendix}{Appendix}{Appendices}

\title{ZGCM-1.5-27B: A Fully Open Study of the Gains and Limits of Benchmaxxing in Post-Training}

\author[1,2]{ZGCM Team}
\affiliation[1]{Zhongguancun Academy}
\affiliation[2]{Zhongguancun Institute of Artificial Intelligence}

\abstract{
  
We study a form of benchmaxxing: using public benchmarks to diagnose capability gaps and guide post-training on newly constructed tasks screened for contamination. We introduce \textbf{ZGCM-1.5-27B}, a fully open model built from Qwen3.8-27B. Through \textbf{Environment--Task RSI}, we iteratively convert model failures into new executable tasks and environments and collect verified successful trajectories. The training tasks span software engineering, terminal operation, and scientific and professional workflows. On in-distribution evaluations, ZGCM-1.5-27B outperforms both Ornith-1.5-122B and Nex-N2.5-397B and exceeds publicly reported GLM-5.2 scores on most benchmarks. It is competitive with GLM-5.2 on held-out out-of-distribution benchmarks such as ALE and OfficeQA-Pro V2. AI4AI infrastructure optimization and quantization-aware post-training further deliver \textbf{\(3.23\times\) faster training and \(3.16\times\) faster MXFP4 inference}. Seven findings highlight three lessons about the gains and limits of benchmaxxing. First, rollout-time skills improve both teacher distillation and self-distillation without being required at inference. Second, training on complementary tasks can improve performance on targeted benchmarks and transfer to tasks that require similar capabilities. Third, higher benchmark scores can come at the expense of user experience with longer reasoning, redundant tool calls, and failures to deliver before the context window runs out. We release the \textbf{model weights, training data, environments, and infrastructure code} to support further research on post-training.

}

\code{\href{https://github.com/zgcagi/ZGCM-1.5}{\texttt{https://github.com/zgcagi/ZGCM-1.5}}}
\newcommand\model[1]{\damodata[Model]{#1}}
\model{\href{https://huggingface.co/zgcagi/ZGCM-1.5-27B}{\texttt{https://huggingface.co/zgcagi/ZGCM-1.5-27B}}}
\newcommand\data[1]{\damodata[Data]{#1}}
\data{\href{https://huggingface.co/datasets/zgcagi/ZGCM-1.5-Data}{\texttt{https://huggingface.co/datasets/zgcagi/ZGCM-1.5-Data}}}

\begin{document}
\thispagestyle{firstheader}
\maketitle
\begingroup\NoHyper\renewcommand{\thefootnote}{}\footnotetext{Corresponding author: Yifei Shen (\href{mailto:shenyifei@bza.edu.cn}{shenyifei@bza.edu.cn}).}\endNoHyper\endgroup
\pagestyle{plain}

\newsavebox{\teaserbox}
\sbox{\teaserbox}{%
  \includegraphics[width=\linewidth,
    height=\dimexpr\pagegoal-\pagetotal-\baselineskip\relax,
    keepaspectratio]{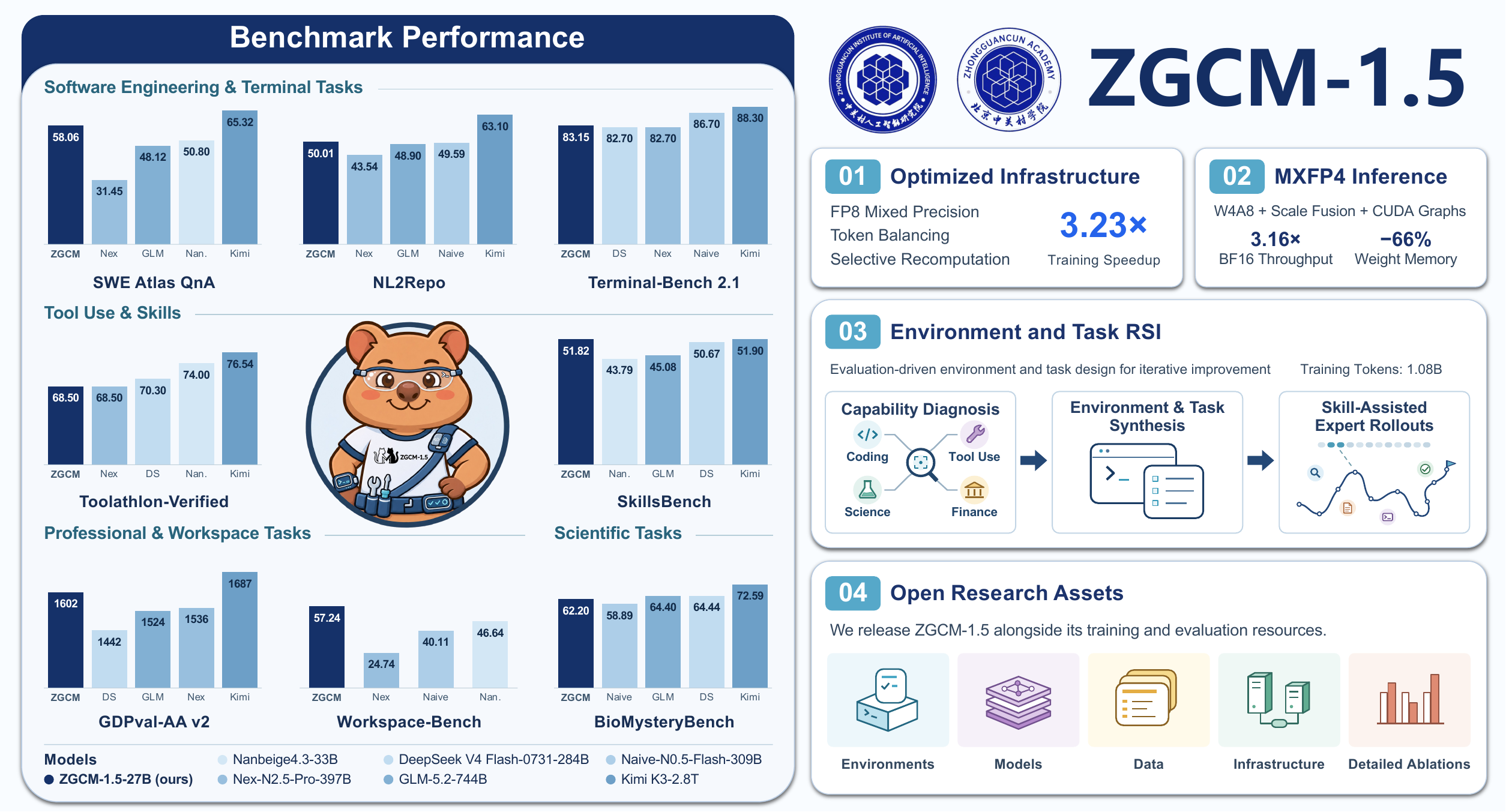}}
\noindent\makebox[\linewidth][c]{%
  \begin{tikzpicture}
    \clip[rounded corners=6pt] (0,0) rectangle
      (\wd\teaserbox,\ht\teaserbox);
    \node[anchor=south west,inner sep=0pt,outer sep=0pt] at (0,0)
      {\usebox{\teaserbox}};
  \end{tikzpicture}}\par

\newpage

\section{Introduction}

Recent frontier models have expanded the capabilities of AI systems in
reasoning, coding, and complex agentic tasks \citep{minimax2026m4,openai2026gpt62,zai2026glm54}.
Yet an agent can score higher on a benchmark and still be more frustrating to
use. It may take more tool calls to produce a result, revisit decisions it
has already made, or run out of context before delivering its work. Yet
public benchmarks are a natural starting point for practitioners deciding
what to improve in post-training. A failed run can pinpoint a missing step,
such as overlooking a required file or submitting a deliverable without
verifying it. Such failures can guide the design of new training tasks.
The question is how much of the resulting improvement carries over to
the work users ask agents to do.

\begin{center}
\begin{minipage}{0.86\linewidth}
\centering
\textbf{When does benchmark-guided post-training make agents more useful
in practice?}
\end{minipage}
\end{center}

We investigate this question with \textbf{ZGCM-1.5-27B}, a fully open
agentic model post-trained from Qwen3.8-27B \citep{qwen2026qwen38}. Building on ZGCM-1 \citep{he2026zgcm1}, we call our approach
\emph{Environment--Task RSI}, where RSI stands for recursive self-improvement.
Failures on public benchmarks guide the construction of new executable
tasks and environments. We screen the new tasks for contamination
and collect verified trajectories for supervised fine-tuning (SFT). After
each training round, we reevaluate the benchmark-specific model and use
its remaining failures to decide what to build next. The resulting
benchmark-derived training sets contain trajectories from newly constructed
tasks. We exclude original benchmark instances and samples identified as
contaminated.

Generating trajectories that the student can learn from is central to
this process. We compare direct teacher distillation, skill-assisted
teacher distillation, and skill-assisted self-distillation. In some pilot
runs, fine-tuning on successful teacher trajectories reduced the student's
performance on the same tasks. This makes the student's response to the
demonstrations an important criterion for teacher selection. Procedural
skills \citep{shen2026skilloptlite,wei2026selfevolvingagentharness} help teachers and the base model complete tasks that are otherwise
difficult to solve. Students can benefit from these demonstrations even
after the explicit skill instructions are removed from their training
prompts and omitted at inference.

ZGCM-1.5-27B improves over the base model across all 16 targeted evaluation
settings, spanning software engineering, terminal operation, professional
and workspace tasks, tool use, and biological data analysis. Its DeepSWE
score rises from 42.20 to 57.50, Terminal-Bench~2.1 from 70.79 to 83.15, and
GDPval-AA~v2 from 1427 to 1602 Elo. Comparisons among benchmark-specific
experts, DomainMix, and the full model suggest why these gains vary.
Tasks in different domains can reinforce shared skills such as locating
information, checking results, and recovering from errors. Specialist
training remains valuable for tasks with particular tools or scoring
rules. The APEX-Agents version change illustrates the limits of such
specialization. Both mixed-domain models retain gains over the base
model across versions, while the expert falls below it on the updated
evaluation.

The held-out evaluations show how far these gains carry. ZGCM-1.5-27B
improves on ALE, OfficeQA-Pro V2, HLE, and SWE-bench Pro, and falls below
the base model on TerminalWorld and BankerToolBench. The contrast between
Terminal-Bench and TerminalWorld suggests that transfer depends on the
operations a task demands, even within the same domain. Higher scores can
also come at the expense of user experience. On FrontierFinance, higher
rubric scores come with more than twice as many tool calls on average.
On some held-out tasks, longer reasoning and repeated tool calls consume
the context budget before the agent can deliver a result. These outcomes
motivate evaluating benchmark-guided post-training through task
performance, transfer, and the work required to reach a usable result.

Our contributions are threefold.

\begin{itemize}[leftmargin=1.5em, itemsep=1.5pt, topsep=1pt, parsep=0pt, partopsep=0pt]
    \item \textbf{A failure-driven pipeline for agentic post-training.}
    We present Environment--Task RSI, an iterative workflow for using
    evaluation failures to construct executable tasks and collect verified
    training trajectories.

    \item \textbf{An empirical study of the gains and limits of benchmaxxing.}
    We report seven findings on rollout supervision, joint training,
    transfer to held-out tasks, robustness to benchmark and evaluator
    updates, and the execution costs that can accompany higher scores.

    \item \textbf{A fully open release.}
    We release the ZGCM-1.5-27B weights, training data, executable
    environments, and infrastructure code. We report a $3.23\times$
    speedup for joint SFT and a $3.16\times$ speedup for inference.
\end{itemize}

\section{Data Preparation}

\subsection{Overview}

\begin{figure*}[!t]
    \centering
    \includegraphics[width=\textwidth]{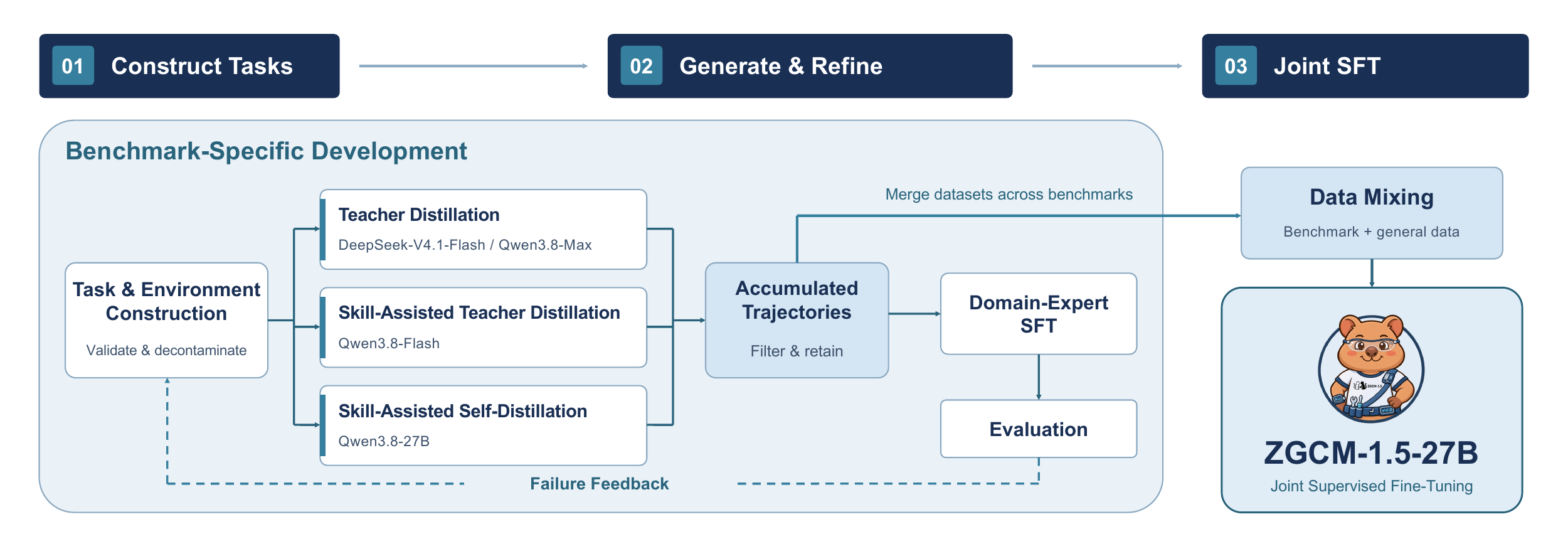}
    \caption{
    Overview of the ZGCM-1.5-27B post-training pipeline.
    For each targeted benchmark, we iteratively construct tasks,
    generate rollouts, accumulate data, and train and evaluate a
    benchmark-specific model, using failures to guide the next round.
    Rollouts come from teacher distillation, skill-assisted teacher
    distillation, or skill-assisted self-distillation.
    We merge the accumulated datasets and upsample smaller datasets
    for joint SFT. All SFT runs start from the original Qwen3.8-27B
    checkpoint. Generated skills are used during rollout generation
    but excluded from student training inputs and evaluation.
    }
    \label{fig:training_pipeline}
\end{figure*}

Figure~\ref{fig:training_pipeline} summarizes our pipeline, which consists of benchmark-targeted task construction, rollout generation, and supervised fine-tuning (SFT) \citep{ouyang2022instructgpt}. We develop training data separately for each targeted benchmark, then combine the resulting datasets to train a single model. All benchmark-specific models and the final joint model are initialized from the same Qwen3.8-27B checkpoint \citep{qwen2026qwen38}. Held-out evaluations are excluded from the training process and used to assess transfer beyond the targeted suite.

For each benchmark, we use model failures to guide task construction. We analyze reference tasks and their execution requirements, decompose them into atomic capabilities and dependent steps, and construct variants through workflow-preserving changes to task evidence or through step expansion and recombination, as appropriate for each benchmark. The resulting tasks are packaged with executable environments and verification mechanisms, then undergo quality validation and decontamination checks. Development proceeds iteratively: failures of the previous benchmark-specific model inform the next round of data construction and rollout collection. We accumulate training data across rounds and retrain each benchmark-specific model from the original checkpoint using the accumulated dataset. This process continues until benchmark performance begins to saturate or the allocated development time is exhausted.

Depending on the dataset, we collect supervision through teacher distillation from DeepSeek-V4.1-Flash \citep{deepseek2026v41flash} or Qwen3.8-Max \citep{qwen2026qwen38max}, skill-assisted teacher distillation from Qwen3.8-Flash \citep{qiu2026qwen38next}, or skill-assisted self-distillation from Qwen3.8-27B \citep{qwen2026qwen38}. For the skill-assisted routes, procedural guidance is optimized using SkillOpt-Lite \citep{shen2026skilloptlite} and supplied during rollout generation. This guidance is excluded from student training inputs and is not provided during evaluation. The resulting execution trajectories form the supervision for SFT.

After benchmark-specific development, we merge the accumulated datasets and train ZGCM-1.5-27B from the original Qwen3.8-27B checkpoint. Smaller datasets are upsampled through repeated sampling to bring their training exposure to a level comparable to that of other datasets. For simplicity, tuning at this joint-training stage is restricted to training hyperparameters, such as the learning rate. The following sections detail task and environment construction, rollout generation, and the benchmark-specific and joint SFT procedures.

\Needspace{10\baselineskip}
\subsection{Task and Environment Construction}
\label{sec:query}

\begin{figure*}[!t]
    \centering
    \includegraphics[width=\textwidth]{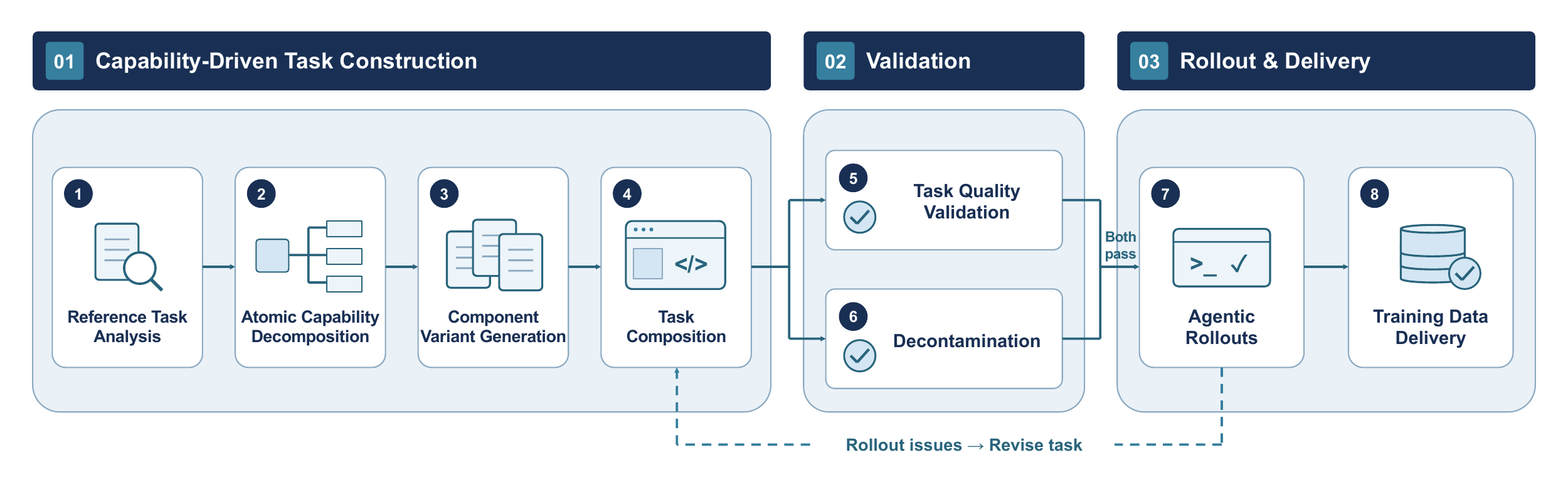}
    \caption{
    Overview of our capability-driven task construction pipeline.
    We analyze failures on reference benchmark tasks, decompose them into
    atomic capability requirements, generate and compose substantively new
    task variants, and perform task-quality validation and decontamination
    before collecting agent rollouts. Issues identified during rollouts are
    fed back into task composition, while accepted trajectories are delivered
    as training data.
    }
    \label{fig:task_construction_pipeline}
\end{figure*}

We construct new training tasks based on model failures on public benchmarks. Related failure-driven task synthesis appears in MiniMax-M4's MSynth system, which uses capability gaps and failure patterns to generate and refine tasks for RL \citep{minimax2026m4}. This approach developed through repeated practical iteration around three considerations: whether new tasks exercise the capabilities the model lacks, whether they differ substantively from the source tasks, and whether successful execution trajectories can be obtained within limited resources. As illustrated in Figure~\ref{fig:task_construction_pipeline}, the resulting pipeline proceeds from failure analysis and capability decomposition to task generation, validation, agentic rollout, and data delivery, with rollout failures providing feedback for task revision. All benchmark branches follow this general approach, while adapting generation and validation procedures to their task types.

\FloatBarrier

We first compare student and teacher performance on individual benchmark tasks. Models assist in organizing failures, while humans select task families to prioritize. Analysis agents examine task instructions, execution traces, tool outputs, and evaluation feedback to identify where the model failed to satisfy a requirement. Reference solutions and test code are consulted when needed, but are not provided to the agents collecting training rollouts. We distinguish environment and evaluator defects from model errors, and separate failures within individual steps from failures at step boundaries or omissions and recovery failures in longer workflows.

We then identify capability-related steps with explicit inputs, outputs, and dependencies. Depending on the benchmark, we preserve these dependencies while replacing task evidence, or expand and recombine steps. For example, a new task may retain document reading and information extraction requirements while changing the objects being processed, the applicable rules, and the subsequent calculations. AutomationBench \citep{automationbench} variants preserve the allowed tool set and core workflow dependencies while revising the business evidence and expected outcomes. Where steps are recombined within or across source tasks, they must form a coherent workflow in which downstream steps actually use upstream results. New tasks should introduce changes to input assets, task structure, or core solution logic, rather than merely rephrasing instructions or replacing numerical values.

We next construct complete task packages, including user requests, input assets, execution environments, and completion criteria, and refine them through review and trial execution. Executable task environments and tests also underpin agent training in SWE-Gym \citep{pan2024swegym} and long-horizon terminal data scaling \citep{zou2026scaling}. Validation checks both that tasks can be completed and that evaluation distinguishes successful solutions from incorrect submissions or shortcuts that bypass essential requirements. Each branch uses verification procedures and decontamination checks appropriate to its tasks; specific implementations are described in the case study and Appendix~\ref{app:benchmarks}. Because benchmarks inform task design, performance on the targeted benchmarks should be interpreted alongside held-out results.

Difficulty is calibrated primarily through teacher trial runs. When tasks repeatedly fail, we first rule out task, environment, and evaluator defects, then consider finer capability decomposition, reduced nonessential workload, or shorter execution chains. These adjustments preserve the central capability requirements while making it feasible to collect successful trajectories within the available time, compute, and context budgets. Revised tasks undergo validation as new versions, rather than being accepted through relaxed scoring criteria. We do not require a uniform step count or success-rate threshold across benchmark branches.

\subsection{Trajectory Generation}
\label{sec:traj}

Our goal is to collect high-quality execution trajectories for agentic tasks within a limited generation budget. Depending on the dataset, we use one of three rollout strategies. First, in teacher rollouts, we sample executions directly from DeepSeek-V4.1-Flash or Qwen3.8-Max. Second, in skill-guided teacher rollouts, we equip Qwen3.8-Flash with procedural guidance optimized using SkillOpt-Lite to improve task execution. Third, in skill-guided self-rollouts, we provide such guidance to the original Qwen3.8-27B model to elicit successful executions for self-distillation. Across all three strategies, we retain trajectories that meet the acceptance criteria for the corresponding dataset. Before supervised fine-tuning, we remove the explicit skill instructions from the prompts used to collect skill-guided rollouts, following the context distillation paradigm \citep{snell2022contextdistillation}.

\subsubsection{Direct Teacher Distillation}

We select rollout teachers on a dataset-by-dataset basis, considering trajectory quality, collection cost, and the student's ability to learn from the demonstrations. Our teachers include DeepSeek-V4.1-Flash, Qwen3.8-Flash, and Qwen3.8-Max. Successful execution by a teacher is a prerequisite for retaining a trajectory, but does not by itself establish its usefulness for student training.

In pilot experiments on some synthetic datasets, fine-tuning Qwen3.8-27B on successful DeepSeek-V4.1-Flash trajectories reduced performance even on the constructed training task instances. This observation motivates a short in-sample check when assessing a teacher's suitability. We fine-tune the original Qwen3.8-27B checkpoint for one epoch on the candidate trajectories and compare performance before and after training on those same constructed task instances. A decline after trajectory schema validation prompts us to consider an alternative teacher. This is a practical selection heuristic, not a measure of generalization or a diagnosis of the cause of degradation.

For datasets where DeepSeek trajectories are ineffective under this check, we consider Qwen3.8-Flash or Qwen3.8-Max. We prefer Qwen3.8-Flash when its trajectories meet our quality criteria, and use Qwen3.8-Max when it provides satisfactory trajectories at an affordable collection volume. We hypothesize that demonstrations from the same model family may be easier for Qwen3.8-27B to learn from, consistent with distribution-mismatch effects in off-policy distillation \citep{agarwal2024onpolicy}. Details of task construction and trajectory collection for each dataset are documented in Appendix~\ref{app:benchmarks}.

\begin{findingbox}{Finding 1: Teacher--Student Compatibility}
Teacher selection should account for how well the student learns from its trajectories, not only whether the teacher solves the tasks. In our pilot experiments, successful demonstrations reduced student performance on some datasets, motivating dataset-specific teacher selection and short training checks.
\end{findingbox}

\subsubsection{Skill-Assisted Teacher Distillation}
\label{sec:skill_assisted_teacher}

\paragraph{Method.}
Our earlier work on Skill and Harness Self-Evolution \citep{shen2026skilloptlite,wei2026selfevolvingagentharness} motivated us to use procedural guidance for tasks that require a sequence of tool-mediated steps. To control trajectory collection costs, we use Qwen3.8-Flash as the rollout teacher. We first optimize a procedural skill with SkillOpt-Lite for three epochs, then freeze it and append it to the teacher's prompt during rollout collection. We filter completed trajectories using task-specific acceptance criteria, remove the explicit skill text from the training prompts, and use the retained trajectories to fine-tune the student.

\paragraph{FrontierFinance case study.}
Qwen3.8-Flash generated 425 rollouts on synthetic financial tasks using the optimized skill. We retained 407 trajectories that passed structural validation and met the rollout filter of $R_{\mathrm{all}} > 40\%$ under the Terra/V5 evaluator, then used them to fine-tune Qwen3.8-27B.

For each task, $R_{\mathrm{all}}$ is the fraction of all rubric criteria satisfied, and $R_{\mathrm{musthave}}$ is the fraction of essential criteria satisfied. We average each metric across tasks and assign zero to unanswered tasks. As shown in Table~\ref{tab:frontierfinance_skill_distillation}, fine-tuning improved Qwen3.8-27B by 9.78 percentage points on $R_{\mathrm{all}}$ and 8.34 points on $R_{\mathrm{musthave}}$. On the same evaluation tasks, mean tool calls per task increased from 49.36 before fine-tuning to 129.69 afterward. Both evaluations were conducted without the skill in the prompt. The increase in tool use alongside higher rubric scores is consistent with the student learning a more tool-intensive execution strategy from the skill-guided Qwen3.8-Flash trajectories, echoing trade-offs between task accuracy and interaction cost observed in agentic post-training \citep{minimax2026m4,deepseek2026v41flash}.

\begin{table}[!htbp]
\centering
\caption{Results on the 220 FrontierFinance \protect\citep{frontierfinance} evaluation tasks. Scores are task-level macro-averages reported as percentages.}
\label{tab:frontierfinance_skill_distillation}
\begin{tabular}{lccc}
\toprule
Model & Skill at evaluation & $R_{\mathrm{all}}$ & $R_{\mathrm{musthave}}$ \\
\midrule
Qwen3.8-27B (base) & No & 48.37 & 56.38 \\
Qwen3.8-27B (base) & Yes & 51.39 & 59.65 \\
Qwen3.8-Flash & No & 60.85 & 67.74 \\
Qwen3.8-Flash & Yes & 64.08 & 71.73 \\
Direct Teacher Distillation & No & 54.59 & 61.43 \\
Skill-assisted Distillation & No & 58.15 & 64.72 \\
\bottomrule
\end{tabular}
\end{table}
\FloatBarrier

\begin{findingbox}{Finding 2: Internalizing Rollout-Time Skills}
Training on skill-guided trajectories can bring students close to teacher performance without requiring the skill at inference time. These gains may come with longer executions and more tool calls.
\end{findingbox}

\subsubsection{Skill-Assisted Self-Distillation}
\label{sec:skill_assisted_self_distillation}

\paragraph{Method.}
To reduce reliance on stronger external teachers, we use the base model itself to generate verified training trajectories for iterative self-training \citep{zelikman2022star,gulcehre2023rest,deepseek2025r1}. Because the base model may struggle on harder tasks, we use multiple procedural skills to broaden the set of tasks on which it can produce useful demonstrations. When tasks can be grouped by workflow, we assign one skill to each group. When a useful partition is difficult to identify, we use multiple versions of a skill applicable to the full task set and pool successful rollouts across versions. We remove the appended skill text before supervised fine-tuning and evaluate the resulting student without the added skills.

\paragraph{Case study 1: Task-family skills for Workspace-Bench.}
For the skill-guided branch on Workspace-Bench \citep{workspacebench}, Qwen3.8-27B executes each newly constructed task with the skill assigned to its source-task family. These skills address recurring execution errors, such as overlooking relevant worksheets or submitting a deliverable without reopening it for verification. We retain rollouts that terminate normally, pass all applicable evaluation criteria, and can be exported for training.

In an earlier, separate self-distillation pilot, we fine-tuned Qwen3.8-27B on 117 successful self-generated trajectories from 36 newly constructed tasks: 103 collected with a skill and 14 without one. Six additional trajectories were reserved for validation. Across four paired evaluations on Workspace-Bench-Lite's 100 tasks, SFT increased the success rate from 14.00\% to 16.50\% and the rubric score from 55.77\% to 60.28\%, without added skills at evaluation. The rubric gain was 4.51 percentage points, with a 95\% interval of $[1.60, 7.64]$. Table~\ref{tab:workspace_self_distillation} also reports the base model with the best skill at inference as a separate reference.

\begin{table}[!htbp]
\centering
\small
\setlength{\tabcolsep}{6pt}
\renewcommand{\arraystretch}{1.2}
\caption{Results on the 100 Workspace-Bench-Lite evaluation tasks. Success rates and rubric scores are reported as percentages, averaged over four paired evaluations for the skill-free runs; the skill-assisted base model is reported as a reference.}
\label{tab:workspace_self_distillation}
\resizebox{0.7\textwidth}{!}{%
\begin{tabular}{@{} l | c c | c c @{}}
\toprule
& \multicolumn{2}{c|}{\thead{Qwen3.8-27B (Base)}} & \multicolumn{2}{c}{\thead{Self-Distilled 27B (Eval w/o Skill)}} \\
\thead{Metric} & \thead{w/o Skill} & \thead{w/ Best Skill (Ref.)} & \thead{After SFT} & \thead{$\Delta$ vs.\ Base} \\
\midrule
Success Rate (\%) & 14.00 & 20.00 & \tbest{16.50} & $+$2.50 \\
Rubric Score (\%) & 55.77 & 66.66 & \tbest{60.28} & $+$4.51 \\
\bottomrule
\end{tabular}}
\end{table}

\paragraph{Case study 2: Pooling skill versions for Toolathlon.}
We use six skill versions, each applicable to the full task set. Qwen3.8-27B scores 65.7 without an added skill and 70.3 with the best individual skill. For training, we collect rollouts on newly constructed variants and filter out trajectories identified as contaminated. We combine successful skill-free rollouts from families where the base model solved the source task with successful skill-guided rollouts from families where it failed. We pool the latter across all six versions, allowing a task to contribute a demonstration whenever a skill version enables a successful execution. In the stricter data recipes, previously solved tasks are those passed in all three baseline runs; other recipes use the pass set from a single baseline run. With just over 100 trajectories and an approximately balanced mixture of the two groups, the best student run scores 69.4 without an added skill, although scores vary across evaluation runs.

We expand the pool with additional successful rollouts on the constructed variants, using earlier SFT checkpoints as rollout models. Continued collection yields over 300 trajectories, with a roughly 1:1 ratio between previously solved and previously unsolved tasks by trajectory count. With this expanded mixture, evaluation scores are more stable, and the student reaches 70.3 without an added skill, matching the base model prompted with the best individual skill. Table~\ref{tab:toolathon_self_distillation} summarizes these results. The evaluation uses the original Toolathlon \citep{toolathlon} tasks. The SFT runs use trajectories from the filtered set of newly constructed variants.

\begin{table}[!htbp]
\centering
\small
\setlength{\tabcolsep}{6pt}
\renewcommand{\arraystretch}{1.2}
\caption{Toolathlon results with and without skills at evaluation. The initial-pool result is the best student run, and the expanded pool adds trajectories from earlier SFT checkpoints. Training uses filtered task variants; evaluation uses the original benchmark tasks.}
\label{tab:toolathon_self_distillation}
\resizebox{0.8\textwidth}{!}{%
\begin{tabular}{@{} l | c c | c c c @{}}
\toprule
& \multicolumn{2}{c|}{\thead{Qwen3.8-27B (Base)}} & \multicolumn{3}{c}{\thead{Self-Distilled 27B (Eval w/o Skill)}} \\
\thead{Metric} & \thead{w/o Skill} & \thead{w/ Best Skill (Ref.)} & \thead{Initial Pool} & \thead{Expanded Pool} & \thead{$\Delta$ vs.\ Base} \\
\midrule
Toolathlon Score (\%) & 65.7 & 70.3 & 69.4 & \tbest{70.3} & $+$4.6 \\
\bottomrule
\end{tabular}}
\end{table}

\begin{findingbox}{Finding 3: Multi-Skill Self-Distillation}
Skill-assisted self-distillation can improve a model's task performance without requiring skills at inference time. In practice, we recommend using multiple skills per dataset, either tailored to task families or as alternative versions, to broaden the pool of successful self-generated trajectories.
\end{findingbox}

\subsection{Data Mix}
\begin{figure}[htbp]
    \centering
    \includegraphics[width=\linewidth]{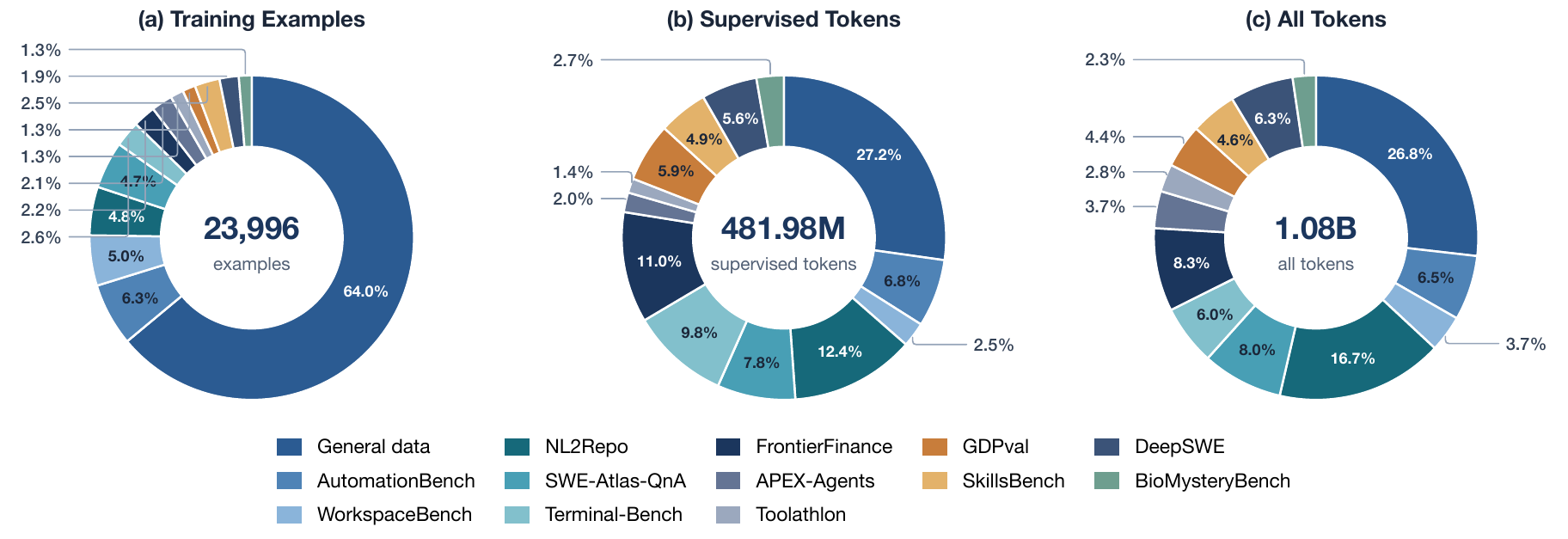}
    \caption{Training data composition by (a) number of examples, (b) number of supervised tokens, and (c) number of all tokens. Each example corresponds to one training window; supervised tokens are positions included in the loss, while all tokens include both supervised and non-supervised positions. Colors identify the same data sources across all three panels.}
    \label{fig:data_mix}
\end{figure}

ZGCM-1 \citep{he2026zgcm1} showed that including general training data improves performance on agentic tasks. We therefore include queries from public datasets and our earlier data collections covering math, search, coding, and chat. For each query in the general data category, we generate a new rollout with Qwen3.8-27B. Figure~\ref{fig:data_mix} summarizes the resulting mixture of 23,996 training examples (sequence windows), 481.98 million supervised tokens, and 1.08 billion total tokens. General data accounts for 64.0\% of examples but 27.2\% of supervised tokens, reflecting the longer supervised sequences in several benchmark-specific datasets.

\section{Model Training}
\label{sec:train}

\subsection{Model Training and Infrastructure Design}

We fine-tune Qwen3.8-27B \citep{qwen2026qwen38} on our training data with a maximum sequence length of 262,144 tokens, while keeping the vision encoder and merger frozen. Our final model uses FP8 mixed-precision training \citep{deepseek2024v3} on 64 GPUs with fully sharded data parallelism (FSDP) \citep{zhao2023fsdp}, which shards parameters, gradients, and optimizer states.

\begin{figure}[t]
    \centering
    \includegraphics[width=\linewidth]{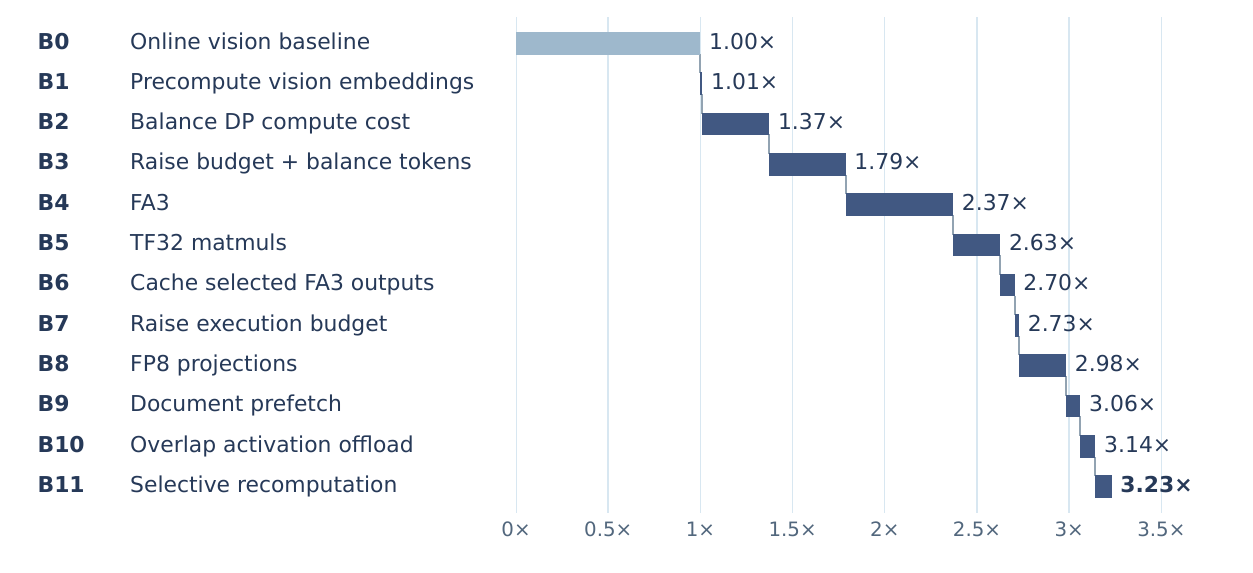}
    \caption{Three-epoch joint SFT speedup on 64 GPUs relative to B0 (40\,h\,58\,min).}
    \label{fig:sft-speedup}
\end{figure}

AI for AI (AI4AI) uses AI systems to advance AI research and development. A longer-term goal is recursive self-improvement (RSI), in which advances made by one system improve its capacity, or that of its successors, to make further advances. Training infrastructure offers a concrete opportunity for AI agents to accelerate this process by reducing the time required to run experiments \citep{researchboost2026infra,nvlabs2026kda,wu2026rsibench}. We built a harness that let an AI agent autonomously optimize the training pipeline for ZGCM-1.5-27B. For the full-run sweep, we fixed the data mixture, supervision masks, global batch size, and hardware allocation. At each iteration, the agent profiled the current configuration to identify bottlenecks, implemented and benchmarked candidate optimizations, and carried forward the changes that reduced training time. The harness checked global batch membership when redistributing samples and exposed both data-wait and optimizer-update timings. Figure~\ref{fig:sft-speedup} summarizes the resulting changes on the joint training workload.

\paragraph{Balancing long trajectories.}
The baseline (B0) decodes images and runs the frozen vision stack during training. Decoupling vision encoding from language-model training \citep{meituan2025longcatomni,kimi2026k25,minimax2026m4}---implemented here by precomputing embeddings from the frozen vision stack \citep{minimax2026m4} (B1)---saves 26 minutes. Redistributing long trajectories across GPUs yields a larger gain. Within each global batch, following longest-processing-time greedy load balancing \citep{graham1969bounds,minimax2026m4}, the agent orders samples by decreasing length $L$ and assigns each to the available data-parallel group with the lowest accumulated cost, using $L+4\times10^{-6}L^2$ per sample (B2). This change alone cuts training time from 40\,h\,32\,min to 29\,h\,50\,min. The agent then raises the execution budget from 32,768 to 49,152 tokens per GPU and swaps samples between groups to fit the corresponding group token budget where possible (B3). The dynamic microbatcher splits groups that exceed the budget. Together these two changes bring training time to 22\,h\,55\,min.

\paragraph{Kernel optimizations and token budgets.}
Switching full-attention layers from FlashAttention-2 \citep{dao2023flashattention2} to FlashAttention-3 \citep{shah2024flashattention3} (B4) saves another 5\,h\,38\,min. Enabling TF32 for FP32 matrix multiplications (B5) accelerates the backward pass of the fused language-model head loss, including the products that compute gradients for hidden states and output weights. Selective activation recomputation trades activation storage for recomputation cost \citep{chen2016sublinear,korthikanti2022recomputation}. The agent modifies block-level activation checkpointing to retain the FlashAttention-3 forward output when the local hidden state contains at most 32,768 token positions (B6). Longer inputs use ordinary block recomputation. The B7 configuration increases the execution budget to 57,344 tokens per GPU while keeping the sampler target at 49,152, bringing three-epoch training time from 40\,h\,58\,min to 15\,h\,01\,min ($2.73\times$ speedup).

\paragraph{FP8, prefetching, and activation management.}
We use tensorwise FP8 for selected linear projections (B8) and prefetch the next document on the host (B9). We overlap device-to-host activation transfers with computation at checkpoint boundaries (B10). We also avoid recomputing short microbatches by retaining their activations and skip the terminal MLP projection where its output is unnecessary during recomputation (B11). Across all eleven stages, three-epoch training time on 64 GPUs falls from 40\,h\,58\,min to 12\,h\,41\,min, a $3.23\times$ speedup.

\subsection{Post-training with MXFP4}
\label{sec:mxfp4-post-training}

\para{Diagnostic sensitivity screen.}
Before fine-tuning, we ran a small diagnostic screen on the frozen Qwen3.8-27B checkpoint to identify decoder weight groups sensitive to coarse quantization. Starting from a configuration that quantized 400 large decoder weight matrices to MXFP4 by round-to-nearest (RTN), we restored one candidate group of layers or projections at a time to BF16. Every variant shared the unmodified checkpoint, identical evaluation inputs, and BF16 forward computation. We evaluated sixteen test blocks of 1,024 tokens (alongside eight validation blocks) from WikiText-2~\citep{merity2016pointer} and 64 questions from ARC-Easy~\citep{clark2018arc}. For ARC-Easy, we applied a softmax over the mean token log-probabilities of the candidate answers and recorded the negative log-likelihood (NLL) of the correct choice. Relative to the 400-matrix MXFP4 baseline (WikiText-2 test perplexity 8.6709 and ARC-Easy choice NLL 1.2099), two single-group ablations informed our precision assignment. Restoring only the large projections in the final two decoder layers reduced WikiText-2 test perplexity to 8.5425. Restoring only the Gated DeltaNet output projections reduced ARC-Easy choice NLL to 1.1439. These observations motivated using higher precision for both groups during post-training.

\para{Precision assignment and numerical format.}
Following these two observations, we assign 340 of the 400 screened decoder matrices to MXFP4. Taking the union of the large projections in the final two layers and the Gated DeltaNet output projections yields 60 unique decoder matrices, counting overlapping projections once. We protect these 60 decoder matrices together with the language-model head using W8A16, giving 61 W8A16 matrices in total, while all remaining parameters retain their original precision. Both formats partition each weight row into groups of 32 consecutive elements along the input dimension. Our W8A16 path uses symmetric INT8 codes in $[-127, 127]$ with a per-group power-of-two scale and BF16 activations, applying quantize--dequantize (QDQ) to the FP32 language-model head immediately before the fused cross-entropy loss. For MXFP4~\citep{ocp2023microscaling}, each group $W_g$ shares an E8M0 scale $s_g = 2^{e_g}$ and represents elements in E2M1 (maximum magnitude $6$). In our implementation, nonzero groups use the clipped exponent
\begin{equation}
    \begin{aligned}
        &e_g = \operatorname{clip}\!\left(\left\lceil \log_2\!\left(\frac{\max_i |W_{g,i}|}{6}\right) \right\rceil, -126, 127\right), \\
        &Q_g(W_g) = s_g R_{\mathrm{E2M1}}\!\left(\frac{W_g}{s_g}\right),
    \end{aligned}
\end{equation}
where $R_{\mathrm{E2M1}}$ rounds each scaled value to the nearest E2M1 code and resolves exact midpoint ties toward smaller magnitude. A custom kernel fuses scale computation, rounding, and dequantization within the QDQ operation to emit BF16 dequantized weights for eligible decoder linear layers.

\para{Quantization-aware supervised fine-tuning.}
We train this mixed-precision configuration using dynamic RTN QDQ and a straight-through estimator (STE)~\citep{bengio2013straightthrough} for supervised fine-tuning. The MXFP4 run starts from the unmodified Qwen3.8-27B checkpoint with the vision encoder and merger frozen and uses Adam ($\beta_1 = 0.9$, $\beta_2 = 0.95$) with a cosine learning-rate schedule from $2\times 10^{-6}$ to $2\times 10^{-7}$ and no warmup. Each quantized decoder projection recomputes group scales from the current weights, applies its assigned QDQ operator, and multiplies the dequantized weights and activations in BF16. During backpropagation, an identity surrogate Jacobian passes gradients with respect to the dequantized weights directly through the QDQ operation, and Adam updates the underlying FP32 master weights. As the master weights evolve, each forward pass recomputes the scales and rounding from the updated weights.

\par
\para{W4A8 serving.}
Our vLLM~\citep{kwon2023pagedattention} adapter loads packed MXFP4 weights directly from the checkpoint. Each block of 32 weights shares one E8M0 scale and stores its weights as 4-bit E2M1 values. For the main decoder projections, the adapter quantizes activations to E4M3 per token and uses FP8 Tensor Cores for matrix multiplication. The protected projections and output head retain 8-bit weights and BF16 activations. Packing the weights reduces memory traffic during decoding and leaves more room for the key--value (KV) cache. During prefill, FP8 kernels can also speed up compute-bound projections.

\section{Experiments}
\subsection{In-distribution Performance}
\label{sec:in_distribution}

We evaluate ZGCM-1.5-27B on the twelve benchmark families that guided training data construction in Appendix~\ref{app:benchmarks}: DeepSWE \citep{deepswe}, NL2Repo \citep{nl2repo}, SWE Atlas \citep{sweatlas}, Terminal-Bench \citep{terminalbench}, GDPval \citep{patwardhan2025gdpval}, AutomationBench \citep{automationbench}, APEX-Agents \citep{apexagents}, FrontierFinance \citep{frontierfinance}, Toolathlon \citep{toolathlon}, SkillsBench \citep{skillsbench}, Workspace-Bench \citep{workspacebench}, and BioMysteryBench \citep{biomysterybench}. Table~\ref{tab:in_distribution} reports results for the trained model, its Qwen3.8-27B \citep{qwen2026qwen38} base, and five other open-weight comparison models with fewer than 400B total parameters: AREX-2-27B \citep{qian2026arex2}, Nanbeige4.3-33B \citep{nanbeige2026nanbeige43}, Ornith-1.5-122B \citep{ornith2026ornith15}, Naive-N0.5-Flash \citep{naiveai2026naiven05}, and Nex-N2.5-Pro \citep{nexagi2026nexn25}. We also include GLM-5.2 \citep{glm5team2026glm5,zai2026glm52} and Kimi K3 \citep{kimi2026k3} as previous-generation flagship references.

\begin{table*}[!htbp]
\centering
\caption{In-distribution performance. Scores are percentages except for GDPval-AA v2, which reports Elo. Among models below 400B total parameters, bold dark-blue cells mark the highest reported score on each row and light-blue cells mark the second-highest. The first two column groups are organized by total parameter count.}
\label{tab:in_distribution}
\begingroup
\footnotesize
\setlength{\tabcolsep}{4.5pt}
\renewcommand{\arraystretch}{1.15}
\def\IDbest#1{\cellcolor{idBestBlue}\tbest{#1}}
\def\IDsecond#1{\cellcolor{idSecondBlue}#1}
\def\IDgroup#1{\multicolumn{10}{@{}l@{}}{\hspace{3pt}\thead{#1}}\\}
\adjustbox{max width=\textwidth}{%
\begin{NiceTabular}{@{} l@{\hspace{6pt}} | c c c c | c c c | c c @{}}
\toprule
& \multicolumn{4}{c|}{\thead{Below 100B}}
& \multicolumn{3}{c|}{\thead{100B to below 400B}}
& \multicolumn{2}{c}{\thead{Public flagship references}} \\
\thead{Benchmark}
& \shortstack{\thead{ZGCM-1.5}\\\thead{27B}}
& \shortstack{\thead{Qwen3.8}\\\thead{27B}}
& \shortstack{\thead{AREX-2}\\\thead{27B}}
& \shortstack{\thead{Nanbeige4.3}\\\thead{33B}}
& \shortstack{\thead{Ornith-1.5}\\\thead{122B}}
& \shortstack{\thead{Naive-N0.5}\\\thead{Flash, 309B}}
& \shortstack{\thead{Nex-N2.5}\\\thead{Pro, 397B}}
& \shortstack{\thead{GLM-5.2}\\\thead{744B}}
& \shortstack{\thead{Kimi K3}\\\thead{2.8T}} \\
\midrule
\IDgroup{Software Engineering and Terminal Tasks}
\tmetric{DeepSWE v1.1} & 57.50 & 42.20 & 38.90 & \IDsecond{63.70} & 25.70 & \IDbest{67.80} & 55.80 & 43.78 & 68.51 \\
\tmetric{NL2Repo (OpenHands)} & \IDbest{50.01} & 44.83 & 38.72 & 41.37 & 43.91 & \IDsecond{49.59} & 43.54 & 48.90 & 63.10 \\
\tmetric{SWE Atlas QnA} & \IDbest{58.06} & 47.37 & 34.68 & \IDsecond{50.80} & 50.00 & \textemdash & 31.45 & 48.12 & 65.32 \\
\tmetric{Terminal-Bench 2.1} & \IDsecond{83.15} & 70.79 & 73.03 & 80.90 & 81.20 & \IDbest{86.70} & 82.70 & 82.70 & 88.30 \\
\midrule
\IDgroup{Professional Workflows and Financial Research}
\tmetric{GDPval-AA v2 (Elo)} & \IDbest{1602} & 1427 & 1267 & 1348 & 1245 & \textemdash & \IDsecond{1536} & 1524 & 1687 \\
\tmetric{AutomationBench (Pass@1)} & \IDsecond{50.08} & 40.00 & 32.17 & \IDbest{56.33} & 21.33 & 30.58 & 38.17 & 26.17 & 46.67 \\
\tmetric{APEX-Agents 1.0 (Mean)} & \IDsecond{44.56} & 43.33 & 41.42 & 34.87 & \IDbest{48.07} & 21.14 & 36.28 & 52.20 & 55.40 \\
\tmetric{APEX-Agents 1.0 (Pass@1)} & \IDsecond{31.46} & 29.79 & 27.50 & 21.94 & \IDbest{32.08} & 8.33 & 23.54 & 35.60 & 39.30 \\
\tmetric{FrontierFinance} & \IDbest{59.02} & \IDsecond{48.37} & 42.79 & 47.86 & 33.81 & \textemdash & 37.90 & 42.80 & 46.40 \\
\midrule
\IDgroup{Tool Use and Procedural Skills}
\tmetric{Toolathlon-Verified (Pass@1)} & 68.50 & 65.70 & 54.60 & \IDbest{74.00} & \IDsecond{70.80} & \textemdash & 68.50 & 59.88 & 76.54 \\
\tmetric{SkillsBench} & \IDbest{51.82} & 38.38 & 39.54 & \IDsecond{43.79} & 30.47 & 30.89 & 20.33 & 45.08 & 51.90 \\
\midrule
\IDgroup{Document and Workspace Workflows}
\tmetric{Workspace-Bench (Success)} & \IDbest{12.63} & \IDsecond{9.54} & 8.25 & 8.76 & 7.47 & 4.12 & 3.35 & \textemdash & \textemdash \\
\tmetric{Workspace-Bench (Micro Rubric)} & \IDbest{57.24} & \IDsecond{57.22} & 52.01 & 46.64 & 51.06 & 40.11 & 24.74 & \textemdash & \textemdash \\
\tmetric{Workspace-Bench-Lite (Success)} & \IDbest{22.00} & \IDsecond{18.00} & 15.00 & 16.00 & 13.00 & 7.00 & 6.00 & \textemdash & \textemdash \\
\tmetric{Workspace-Bench-Lite (Micro Rubric)} & \IDbest{67.30} & \IDsecond{63.51} & 58.81 & 51.57 & 55.62 & 48.43 & 29.62 & 69.30 & 72.38 \\
\midrule
\IDgroup{Biological Data Analysis}
\tmetric{BioMysteryBench} & \IDbest{62.20} & 55.56 & 52.22 & 44.44 & 57.78 & \IDsecond{58.89} & 57.78 & 64.40 & 72.59 \\
\bottomrule
\end{NiceTabular}}
\endgroup
\end{table*}

The flagship DeepSWE v1.1 results are Pass@1 scores from \href{https://deepswe.datacurve.ai/artifacts/v1.1/leaderboard-live.json}{Datacurve}, using mini-SWE-agent \citep{yang2024sweagent} at maximum reasoning effort for both models. For SWE Atlas QnA, Scale reports \href{https://labs.scale.com/leaderboard/sweatlas-qna}{GLM-5.2 with mini-SWE-agent} (three-run board) and \href{https://labs.scale.com/leaderboard/swe-atlas?tab=qna}{Kimi K3 with Kimi Code CLI} \citep{moonshot2026kimicode} (updated single-run board). For Terminal-Bench 2.1, \citet{zai2026glm52} reports GLM-5.2 with Claude Code \citep{anthropic2026claudecode}, averaged over five runs, and \href{https://github.com/MoonshotAI/Kimi-K3/blob/main/README.md}{Moonshot AI} reports Kimi K3 with Kimi Code \citep{moonshot2026kimicode}. Both GDPval-AA v2 ratings use Stirrup \citep{artificialanalysis2026stirrup} and come from separate Artificial Analysis snapshots for \href{https://artificialanalysis.ai/articles/glm-5-2-is-the-new-leading-open-weights-model-on-the-artificial-analysis-intelligence-index}{GLM-5.2} and \href{https://artificialanalysis.ai/articles/deepseek-v4-flash-0731-scores-50-on-the-artificial-analysis-intelligence-index-10-points-above-previous-deepseek-v4-flash}{Kimi K3}. For SkillsBench, \href{https://www.vals.ai/benchmarks/skillsbench}{Vals AI} evaluates GLM-5.2 with OpenHands \citep{wang2025openhands} and supplied skills. Atria Dawn \citep{guo2026atriadawn} evaluates Kimi K3 with OpenHands on a 79-task subset that excludes multimodal tasks, and averages three runs.

The public Toolathlon-Verified scores use Pass@1, averaged across three independent runs. The AutomationBench flagship references use Pass@1 with strict task scoring on \href{https://github.com/zapier/AutomationBench}{Zapier's 600-task public set} at maximum reasoning effort. On AutomationBench-AA, which grades partial completion on a separate private split, GLM-5.2 scores 28.4\% and Kimi K3 scores 58.3\%. The FrontierFinance row uses Samaya's $R_{\mathrm{all}}$ metric. Samaya also reports $R_{\mathrm{must\mbox{-}have}}$ scores of 50.1\% and 56.4\%, and StepFun reports a separate FrontierFinance result of 62.6\% for Kimi K3. See the \href{https://huggingface.co/datasets/hkust-nlp/Toolathlon-Verified_Trajectories}{Toolathlon runs}, the \href{https://artificialanalysis.ai/evaluations/automationbench-aa}{AutomationBench-AA evaluation}, the FrontierFinance paper \citep{frontierfinance}, and the \href{https://www.stepfun.com/step-5-preview}{StepFun evaluation}.

The public flagship scores are external references that can differ in harness, inference budget, or task set. For GLM-5.2, the NL2Repo score comes from Z.ai's model card \citep{zai2026glm52}, which leaves the harness unspecified. The APEX-Agents~1.0 scores come from \href{https://www.mercor.com/apex}{Mercor's August 2026 leaderboard update}. The Workspace-Bench-Lite Micro Rubric scores for GLM-5.2 and Kimi K3 are pooled rubric pass rates on the original tasks from Table~1 of Recursive Environment Scaling \citep{jing2026res}, which used one attempt of up to 50 turns per task. The BioMysteryBench references come from POSEIDON \citep{zhang2026poseidon} for GLM-5.2, using a harness based on mini-SWE-agent \citep{yang2024sweagent}, and \href{https://www.vals.ai/benchmarks/biomysterybench}{Vals AI} for Kimi K3, using Terminus 2 \citep{terminalbench}.

ZGCM-1.5-27B outperforms its Qwen3.8-27B base on all 16 settings in which both were evaluated. DeepSWE rises from 42.20 to 57.50, Terminal-Bench~2.1 from 70.79 to 83.15, and GDPval-AA v2 from 1427 to 1602 Elo. The model also improves from 47.37 to 58.06 on SWE Atlas QnA, from 40.00 to 50.08 on AutomationBench, from 48.37 to 59.02 on FrontierFinance, and from 38.38 to 51.82 on SkillsBench. Smaller gains are observed on APEX-Agents~1.0 and Toolathlon-Verified.

Among models with fewer than 400B total parameters, ZGCM-1.5-27B obtains the highest reported scores on GDPval-AA v2, NL2Repo with OpenHands, SWE Atlas QnA, FrontierFinance, SkillsBench, and BioMysteryBench. It ranks second on Terminal-Bench~2.1, AutomationBench, and both APEX-Agents~1.0 metrics. Its performance is close to or above Nex-N2.5-Pro on DeepSWE, Terminal-Bench~2.1, and GDPval-AA v2, with respective scores of 57.50 versus 55.80, 83.15 versus 82.70, and 1602 versus 1536. The comparison varies across tasks: Naive-N0.5-Flash leads on DeepSWE and Terminal-Bench~2.1, while Nanbeige4.3-33B leads on AutomationBench.

\subsection{Out-of-distribution Performance}

Table~\ref{tab:ood_results} compares the three models evaluated under identical settings. ZGCM-1.5-27B achieves the highest scores on ALE \citep{sun2026agentslastexam}, OfficeQA-Pro V2 \citep{opsahlong2026officeqa,databricks2026officeqav2}, HLE \citep{cais2026hle}, and SWE-bench Pro \citep{deng2026swebenchpro}. Relative to Qwen3.8-27B, it gains 10.00 percentage points on OfficeQA-Pro V2, 4.70 on HLE, and 5.50 on SWE-bench Pro. Its ALE pass rate rises from 17.14\% to 21.50\%. Public GLM-5.2 scores provide context, with differences in task sets or agent harnesses limiting direct comparison.

\begin{table*}[!htbp]
\centering
\small
\setlength{\tabcolsep}{4.5pt}
\renewcommand{\arraystretch}{1.2}
\caption{Out-of-distribution evaluation. Qwen3.8-27B, AREX-2-27B, and ZGCM-1.5-27B are evaluated using identical task subsets and evaluation settings (HLE and SWE-bench Pro use fixed subsets of 216 and 110 tasks, respectively). Results marked with $\dagger$ are publicly reported reference scores obtained under different benchmark versions, task sets, or harnesses and are not directly comparable. Among models in the controlled evaluation, bold marks the best score on each benchmark and underlining marks the second-best.}
\label{tab:ood_results}
\resizebox{0.8\textwidth}{!}{%
\begin{tabular}{@{} l | c | c c | c c c c @{}}
\toprule
\multirow{2}{*}{\thead{Model}}
& \multirow{2}{*}{\shortstack{\thead{Terminal-}\\\thead{World}}}
& \multicolumn{2}{c|}{\thead{ALE}}
& \multirow{2}{*}{\shortstack{\thead{OfficeQA-}\\\thead{Pro V2}}}
& \multirow{2}{*}{\shortstack{\thead{BankerTool}\\\thead{(Pass@1)}}}
& \multirow{2}{*}{\shortstack{\thead{HLE}\\\thead{w/ Tools}}}
& \multirow{2}{*}{\shortstack{\thead{SWE-bench}\\\thead{Pro}}} \\
& & \thead{Score} & \thead{Pass Rate} & & & & \\
\midrule
Qwen3.8-27B & \tsecond{51.03} & \tsecond{44.43} & \tsecond{17.14} & 33.33 & \tbest{20.00} & 40.70 & 53.60 \\
AREX-2-27B & \tbest{56.19} & 41.89 & 15.24 & \tsecond{35.56} & \tsecond{16.00} & \tsecond{42.10} & \tsecond{58.20} \\
\tbest{ZGCM-1.5-27B} & 46.04 & \tbest{45.94} & \tbest{21.50} & \tbest{43.33} & \tsecond{16.00} & \tbest{45.40} & \tbest{59.10} \\
\midrule
GLM-5.2-744B$^\dagger$ (Public Ref.) & \textemdash & \textemdash & 20.39 & 40.00 & 12.40 & 54.70 & 62.10 \\
\bottomrule
\end{tabular}}
\end{table*}

The full model falls below the base model by 4.99 percentage points on TerminalWorld \citep{chu2026terminalworld} and 4.00 points on BankerToolBench \citep{lau2026bankertoolbench}. TerminalWorld covers a broad range of low-level commands and environment interactions, and its authors report a weak correlation with Terminal-Bench scores (Pearson $r=0.20$). In finance, FrontierFinance \citep{frontierfinance} emphasizes research and evidence synthesis, while BankerToolBench requires end-to-end tool execution and correctly formatted deliverables. These differences help explain why gains on targeted benchmarks may carry over unevenly to related tasks.

\begin{findingbox}{Finding 4: Capability-Aligned Generalization}
Generalization is strongest when target tasks exercise capabilities aligned with those acquired during training. Long-horizon planning, document processing, tool use, and error recovery transfer well to office, reasoning, and software-engineering tasks, but less effectively to low-level terminal interaction and domain-specific financial workflows with strict end-to-end evaluation.
\end{findingbox}

\subsection{Ablation Studies}

We compare four training configurations. Qwen3.8-27B is the base model without post-training. ZGCM-1.5 Domain Expert is trained only on data associated with the corresponding benchmark, with a separate expert model trained for each benchmark. ZGCM-1.5-DomainMix is trained on the union of all benchmark-derived data but excludes general-purpose training data. The full ZGCM-1.5 model additionally incorporates general-purpose data. This comparison isolates the effects of single-domain specialization, multi-domain consolidation \citep{deepseek2025r1,xiaomi2026mimov2flash,ma2026mopd,minimax2026m4}, and general-purpose data on model performance and execution efficiency. We omit Domain Expert from the OOD evaluation because no corresponding training domain exists for these benchmarks, and constructing benchmark-guided synthetic training data from them would turn them into in-distribution tasks.

Table~\ref{tab:in_distribution_ablation} shows that the full model improves over Qwen3.8-27B across all reported settings. The full model outperforms Domain Expert on seven settings and DomainMix on twelve, tying DomainMix on Toolathlon-Verified. It leads on DeepSWE, NL2Repo, SWE Atlas QnA, Terminal-Bench 2.1, AutomationBench, and FrontierFinance. Domain Expert leads on GDPval-AA, both APEX-Agents metrics, Toolathlon-Verified, and the Workspace-Bench evaluations. On Toolathlon-Verified, Domain Expert scores 78.70, 10.20 percentage points above both the full model and DomainMix. DomainMix leads on SkillsBench and BioMysteryBench, where the full model trails it by 2.59 and 3.36 percentage points, respectively.

\begin{table*}[!t]
\centering
\caption{In-distribution ablation results. Scores are percentages except for GDPval-AA v2, which reports Elo. Bold dark-blue cells mark the highest score in each row and light-blue cells mark the second-highest. ZGCM-1.5 Domain Expert denotes a separately trained model for each benchmark.}
\label{tab:in_distribution_ablation}
\begingroup
\small
\setlength{\tabcolsep}{6pt}
\renewcommand{\arraystretch}{1.15}
\def\IDbest#1{\cellcolor{idBestBlue}\tbest{#1}}
\def\IDsecond#1{\cellcolor{idSecondBlue}#1}
\def\IDgroup#1{\multicolumn{5}{@{}l@{}}{\hspace{3pt}\thead{#1}}\\}
\resizebox{0.75\textwidth}{!}{%
\begin{tabular}{@{} l | c | c c c @{}}
\toprule
\thead{Benchmark}
& \shortstack{\thead{ZGCM-1.5}\\\thead{27B}}
& \shortstack{\thead{ZGCM-1.5}\\\thead{Domain Expert}}
& \shortstack{\thead{ZGCM-1.5}\\\thead{DomainMix}}
& \shortstack{\thead{Qwen3.8}\\\thead{27B}} \\
\midrule
\IDgroup{Software Engineering and Terminal Tasks}
\tmetric{DeepSWE v1.1} & \IDbest{57.50} & 48.70 & \IDsecond{53.10} & 42.20 \\
\tmetric{NL2Repo (OpenHands)} & \IDbest{50.01} & \IDsecond{48.75} & 48.73 & 44.83 \\
\tmetric{SWE Atlas QnA} & \IDbest{58.06} & 50.00 & \IDsecond{57.26} & 47.37 \\
\tmetric{Terminal-Bench 2.1} & \IDbest{83.15} & 78.65 & \IDsecond{79.78} & 70.79 \\
\midrule
\IDgroup{Professional Workflows and Financial Research}
\tmetric{GDPval-AA v2 (Elo)} & \IDsecond{1602} & \IDbest{1613} & 1554 & 1427 \\
\tmetric{AutomationBench (Pass@1)} & \IDbest{50.08} & \IDsecond{46.50} & 45.00 & 40.00 \\
\tmetric{APEX-Agents 1.0 (Mean)} & \IDsecond{44.56} & \IDbest{49.06} & 44.37 & 43.33 \\
\tmetric{APEX-Agents 1.0 (Pass@1)} & 31.46 & \IDbest{33.89} & \IDsecond{32.08} & 29.79 \\
\tmetric{FrontierFinance} & \IDbest{59.02} & \IDsecond{58.15} & 58.06 & 48.37 \\
\midrule
\IDgroup{Tool Use and Procedural Skills}
\tmetric{Toolathlon-Verified (Pass@1)} & \IDsecond{68.50} & \IDbest{78.70} & \IDsecond{68.50} & 65.70 \\
\tmetric{SkillsBench} & \IDsecond{51.82} & 50.20 & \IDbest{54.41} & 38.38 \\
\midrule
\IDgroup{Document and Workspace Workflows}
\tmetric{Workspace-Bench (Success)} & \IDsecond{12.63} & \IDbest{14.69} & 11.60 & 9.54 \\
\tmetric{Workspace-Bench (Micro Rubric)} & \IDsecond{57.24} & \IDbest{60.58} & 55.59 & 57.22 \\
\tmetric{Workspace-Bench-Lite (Success)} & \IDsecond{22.00} & \IDbest{23.00} & 18.00 & 18.00 \\
\tmetric{Workspace-Bench-Lite (Micro Rubric)} & \IDsecond{67.30} & \IDbest{69.46} & 63.95 & 63.51 \\
\midrule
\IDgroup{Biological Data Analysis}
\tmetric{BioMysteryBench} & 62.20 & \IDsecond{63.00} & \IDbest{65.56} & 55.56 \\
\bottomrule
\end{tabular}}
\endgroup
\end{table*}

Software engineering and terminal tasks provide practice in shared skills such as locating code, editing files, running tests, and recovering from errors. This may help explain why the full model performs well across these benchmarks. Domain Expert's advantage on several professional and workspace benchmarks may reflect the value of concentrated practice with their particular tools, deliverables, and scoring rules. The overlap between Workspace-Bench and Workspace-Bench-Lite also raises the possibility that including both adds relatively little distinct supervision.

\begin{findingbox}{Finding 5: Synergy and Specialization Trade-offs}
Multi-domain training can benefit from complementary practice in shared execution skills such as locating information, editing files, and recovering from errors, allowing joint models to outperform single-domain experts on several benchmarks. At the same time, benchmark-specific training remains valuable for tasks with particular tools, deliverables, or scoring rules.
\end{findingbox}

Table~\ref{tab:ood_ablation} compares the full model with DomainMix to examine the role of general-purpose data. The full model scores higher on both ALE metrics and on OfficeQA-Pro V2. It also recovers part of DomainMix's deficit relative to the base model on BankerToolBench. DomainMix scores higher on TerminalWorld, HLE, and SWE-bench Pro.

\begin{table*}[!htbp]
\centering
\small
\setlength{\tabcolsep}{4.5pt}
\renewcommand{\arraystretch}{1.2}
\caption{Out-of-distribution ablation results. HLE and SWE-bench Pro are evaluated on fixed subsets of 216 and 110 tasks, respectively. Bold marks the highest score on each benchmark and underlining marks the second-highest. All models are evaluated using identical task subsets and agent configurations.}
\label{tab:ood_ablation}
\resizebox{0.8\textwidth}{!}{%
\begin{tabular}{@{} l | c | c c | c c c c @{}}
\toprule
\multirow{2}{*}{\thead{Model}}
& \multirow{2}{*}{\shortstack{\thead{Terminal-}\\\thead{World}}}
& \multicolumn{2}{c|}{\thead{ALE}}
& \multirow{2}{*}{\shortstack{\thead{OfficeQA-}\\\thead{Pro V2}}}
& \multirow{2}{*}{\shortstack{\thead{BankerTool}\\\thead{(Pass@1)}}}
& \multirow{2}{*}{\shortstack{\thead{HLE}\\\thead{w/ Tools}}}
& \multirow{2}{*}{\shortstack{\thead{SWE-bench}\\\thead{Pro}}} \\
& & \thead{Score} & \thead{Pass Rate} & & & & \\
\midrule
Qwen3.8-27B & \tbest{51.03} & \tsecond{44.43} & 17.14 & \tsecond{33.33} & \tbest{20.00} & 40.70 & 53.60 \\
ZGCM-1.5 DomainMix & \tbest{51.03} & 43.88 & \tsecond{20.00} & 25.56 & 12.00 & \tbest{50.00} & \tbest{62.70} \\
\tbest{ZGCM-1.5-27B} & \tsecond{46.04} & \tbest{45.94} & \tbest{21.50} & \tbest{43.33} & \tsecond{16.00} & \tsecond{45.40} & \tsecond{59.10} \\
\bottomrule
\end{tabular}}
\end{table*}

The execution traces suggest one explanation for the differences on ALE and OfficeQA-Pro V2. In some long-horizon tasks, DomainMix revisits the same hypotheses and repeats tool calls until it runs out of context before producing a deliverable, echoing overthinking and turn-inflation phenomena in reasoning and tool-using agents \citep{chen2024overthinking,minimax2026m4}. These traces highlight the role of stopping decisions and context management in completing long tasks.

\begin{findingbox}{Finding 6: Over-Reasoning and User-Experience Cost}
Optimizing for modern benchmarks can induce excessively long reasoning traces and bloated executions that degrade user experience. Even when benchmark scores improve, agents may spend excessive tokens and latency on repeated deliberation, redundant tool calls, and ineffective recovery attempts---sometimes exhausting the context window before delivering a usable result on held-out tasks.
\end{findingbox}

Table~\ref{tab:apex_version_transfer} examines robustness to a benchmark and evaluator update. Because APEX-Agents 1.0 \citep{apexagents} and 1.1 \citep{apexagents11} use different evaluation specifications, their absolute scores should not be compared directly; instead, we compare each post-trained model with the Qwen3.8-27B base model within the same version. On APEX-Agents 1.0, the Domain Expert improves the mean score and Pass@1 by 5.73 and 4.10 percentage points, respectively, whereas DomainMix and ZGCM-1.5 produce smaller positive gains. The pattern reverses on APEX-Agents 1.1: the Domain Expert falls below the base model by 12.87 points in mean score and 9.58 points in Pass@1, while DomainMix improves the two metrics by 8.56 and 10.00 points and ZGCM-1.5 improves them by 8.67 and 12.09 points. Since the Domain Expert is trained only on synthetic tasks constructed from APEX-Agents 1.0 references and scored with updated rubrics following the 1.0 specification, this reversal is consistent with specialization to the original evaluator. In contrast, the broader mixtures expose DomainMix and ZGCM-1.5 to more diverse execution trajectories, encouraging reusable capabilities that remain effective after the benchmark update. Because the version change may also affect task composition or other evaluation details, we interpret this result as evidence of robustness to evaluator shift rather than definitive proof of rubric overfitting.

\begin{table}[!htbp]
\centering
\small
\setlength{\tabcolsep}{6pt}
\renewcommand{\arraystretch}{1.2}
\caption{Transfer across APEX-Agents benchmark versions. The Domain Expert is trained exclusively on synthetic tasks constructed from APEX-Agents 1.0 references and scored with updated rubrics following the 1.0 specification. Scores and changes relative to Qwen3.8-27B are reported as Mean / Pass@1 in percentage points.}
\label{tab:apex_version_transfer}
\resizebox{0.75\textwidth}{!}{%
\begin{tabular}{@{} l | c c | c c @{}}
\toprule
& \multicolumn{2}{c|}{\thead{APEX-Agents 1.0}} & \multicolumn{2}{c}{\thead{APEX-Agents 1.1 (Updated Evaluator)}} \\
\thead{Model} & \thead{Mean / Pass@1} & \thead{$\Delta$ vs.\ Base} & \thead{Mean / Pass@1} & \thead{$\Delta$ vs.\ Base} \\
\midrule
Qwen3.8-27B & 43.33 / 29.79 & \textemdash & 61.70 / 47.08 & \textemdash \\
Domain Expert & \tbest{49.06} / \tbest{33.89} & $+$5.73 / $+$4.10 & 48.83 / 37.50 & $-$12.87 / $-$9.58 \\
DomainMix & 44.37 / \tsecond{32.08} & $+$1.04 / $+$2.29 & \tsecond{70.26} / \tsecond{57.08} & $+$8.56 / $+$10.00 \\
\tbest{ZGCM-1.5-27B} & \tsecond{44.56} / 31.46 & $+$1.23 / $+$1.67 & \tbest{70.37} / \tbest{59.17} & $+$8.67 / $+$12.09 \\
\bottomrule
\end{tabular}}
\end{table}

\begin{findingbox}{Finding 7: Robustness to Evaluator Shift}
Benchmark-specific training can be brittle under evaluator updates: the APEX-Agents 1.0 Domain Expert improves on the original evaluation but falls below the base model on APEX-Agents 1.1, whereas mixed-domain training improves both versions. Diverse task mixtures therefore favor reusable capabilities over evaluator-specific strategies.
\end{findingbox}

\FloatBarrier
\subsection{MXFP4 Inference Efficiency}
\label{sec:mxfp4-inference-efficiency}

\begin{figure}[!htbp]
    \centering
    \includegraphics[width=\linewidth]{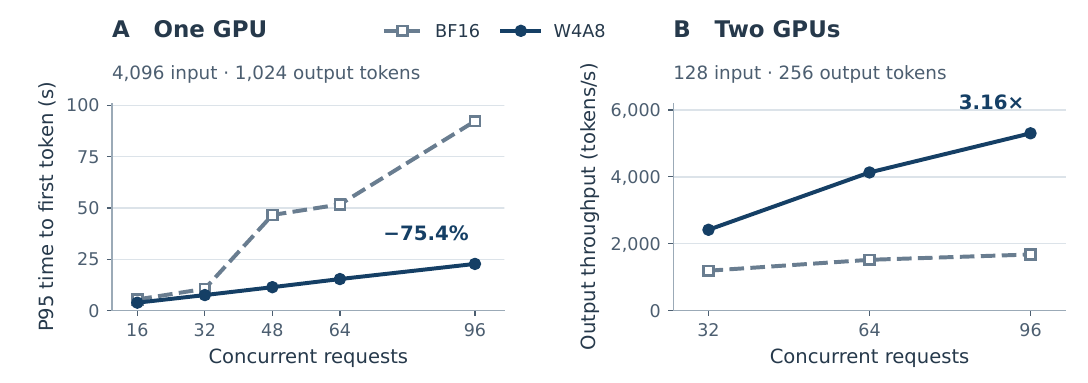}
    \caption{ZGCM-1.5-27B inference. Left, client-measured P95 time to first token on one 80\,GB GPU. Right, aggregate output throughput (tokens/s) at 32, 64, and 96 concurrent requests on two GPUs with about 32\,GiB available per GPU. W4A8 runs two independent replicas and BF16 one sharded replica, with up to 64 active sequences per engine.}
    \label{fig:mxfp4-serving}
\end{figure}

We benchmark ZGCM-1.5-27B in vLLM 0.31.0 using fixed-length synthetic requests with prefix caching disabled (\cref{fig:mxfp4-serving}).

\para{Single GPU.}
On one 80\,GB GPU, W4A8 reduces the model footprint by 65.7\%, from 50.22 to 17.23\,GiB. With 96 concurrent 4K prompts and 1,024 output tokens per request, W4A8 reaches $2.16\times$ BF16 throughput and cuts P95 time to first token from 92.3 to 22.7\,s. At the same output length, throughput reaches $2.24\times$ the baseline with 48 concurrent 8K prompts and $2.14\times$ with 32 concurrent 16K prompts. An FP8 KV cache raises capacity across requests from 0.80 to 1.58 million tokens (Appendix~\ref{app:mxfp4-cache}).

\para{Two GPUs.}
With about 32\,GiB per GPU for serving, each GPU holds a full W4A8 replica. A BF16 replica spans both GPUs. For 96 simultaneous requests with 128 input and 256 output tokens each, the two W4A8 replicas together generate 5,302 tokens/s, $3.16\times$ the BF16 rate of 1,678 tokens/s.

\FloatBarrier

\section{AI4AI in Synthetic Data Construction}
\label{sec:ai4ai-synthesis}

We assess AI autonomy in the synthetic data construction workflow for ZGCM-1.5 across eight dimensions: synthesis planning, seed selection, task construction, input and environment construction, solution generation, quality verification, deduplication and decontamination, and data mixture and feedback optimization. Fourteen participants completed all eight ratings, providing 112 ratings in total.

The rubric (Table~\ref{tab:ai4ai-levels}) describes how humans and AI share responsibility for decisions and execution. At L1, AI assists with individual steps. At L2, AI follows predefined rules and procedures. At L3, AI adapts routine workflows using feedback, while humans approve consequential changes. At L4, AI plans, executes, verifies, and revises work within human-defined objectives, budgets, and constraints. L5 denotes continual self-improvement: AI uses feedback across batches to revise methods or decision rules, validates the changes, and retains or rolls them back. This task-specific L5 definition differs from the full-autonomy criterion in ZGCM-1 \citep{he2026zgcm1}, which includes autonomous research-objective formation.

\begin{table*}[!htbp]
\centering\small
\setlength{\tabcolsep}{7pt}
\renewcommand{\arraystretch}{1.2}
\caption{Autonomy levels for synthetic data construction. The levels describe responsibility and the need for human intervention. L5 denotes continual self-improvement in this questionnaire.}
\label{tab:ai4ai-levels}
\begin{NiceTabularX}{\textwidth}{@{} l l X[l] @{}}
\toprule
\thead{Level} & \thead{Name} & \thead{Defining criterion} \\
\midrule
\rowcolor{tblStripe} \theadours{L1} & Manual Assistance & Humans direct and check the workflow; AI assists with individual steps. \\
\theadours{L2} & Partial Automation & AI executes fixed human-defined rules and procedures. \\
\rowcolor{tblStripe} \theadours{L3} & Conditional Autonomy & AI adapts routine workflows using feedback; humans confirm consequential changes. \\
\theadours{L4} & Goal-bounded Autonomy & AI plans, executes, verifies, and revises work within human-defined objectives, budgets, and constraints. \\
\rowcolor{tblStripe} \theadours{L5} & Continual Self-improvement & AI updates methods or decision rules across batches, validates changes, and retains or rolls them back. \\
\bottomrule
\end{NiceTabularX}
\end{table*}

Execution-oriented dimensions receive higher autonomy ratings. Input and environment construction receives 12 L4 ratings out of 14 (85.7\%), with the remaining two at L3. Task construction receives nine L4 ratings (64.3\%). Solution generation receives seven L4 and three L5 ratings, giving ten ratings at L4 or L5 (71.4\%). In contrast, synthesis planning receives 11 L2 ratings (78.6\%), and data mixture and feedback optimization receives eight L2 ratings (57.1\%). Under this rubric, the distribution indicates greater perceived autonomy in constructing and solving tasks within established objectives, while planning and data mixture decisions depend more on human-defined procedures.

\begin{figure*}[!ht]
\centering
\includegraphics[width=0.96\textwidth]{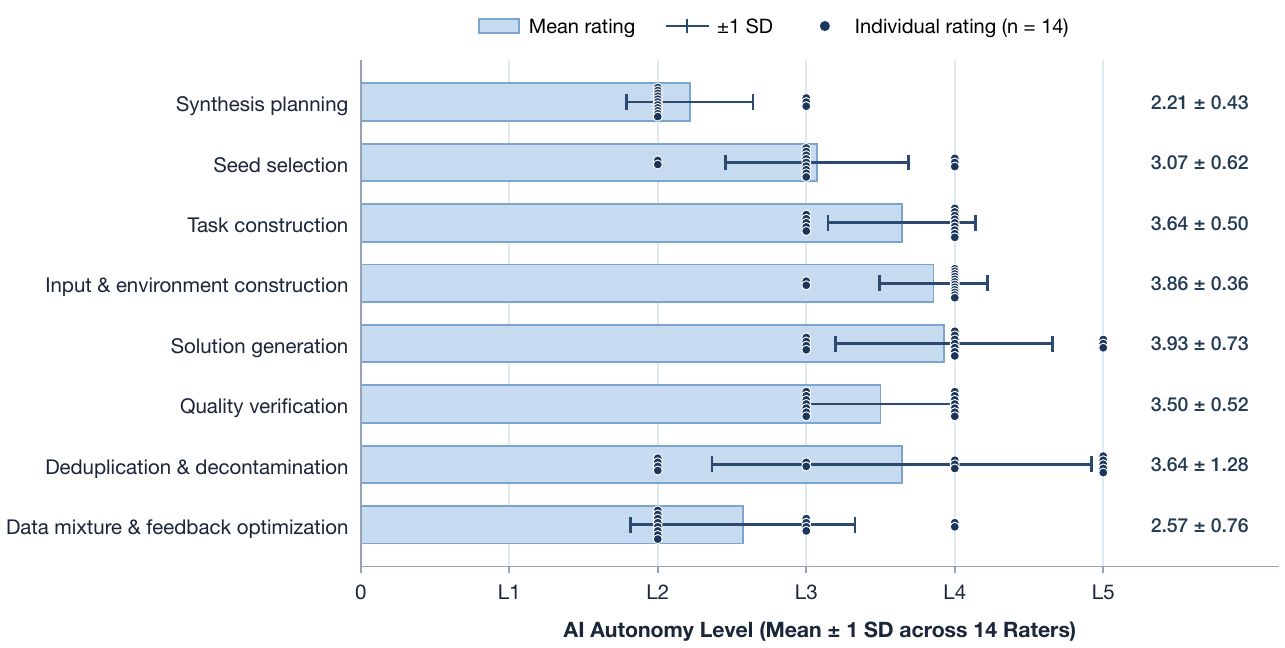}
\caption{Autonomy ratings for eight dimensions of synthetic data construction in ZGCM-1.5. Each dimension has 14 ratings. Light-blue bars denote means, error bars denote $\pm1$ sample standard deviation, and dark-blue circles denote individual ratings. Zero is a plotting baseline, not a rating category. Vertical offsets separate coincident observations and carry no quantitative meaning. Error bars are not confidence intervals. L5 denotes continual self-improvement under the present rubric.}
\label{fig:ai4ai-ratings}
\end{figure*}

Agreement varies across dimensions. Seed selection is most often rated L3 (9/14), while quality verification is evenly split between L3 and L4. Deduplication and decontamination has the widest distribution, with four L2, two L3, three L4, and five L5 ratings. Its mean of 3.64 and sample standard deviation of 1.28 reflect substantial variation in participant judgments. Figure~\ref{fig:ai4ai-ratings} reports the mean, sample standard deviation, and individual ratings for each dimension. Appendix~\ref{app:ai4ai} provides the task-specific criteria and all participant ratings.

\section{Conclusion, Limitations, and Future Directions}
\label{sec:conclusion}

\subsection{Conclusion}

Public benchmarks can guide what an agent learns next. In ZGCM-1.5, we use failures on benchmark tasks to identify capability gaps, build new executable tasks and environments, and collect verified trajectories for supervised fine-tuning. This failure-driven process improves performance across the targeted evaluations and on several held-out tasks.

The results also show where those gains carry over. On APEX-Agents, the benchmark-specific expert improves over the base model on version 1.0 and falls below it on version 1.1. Both mixed-domain models improve over the base model on both versions. The full model improves on Terminal-Bench and declines on TerminalWorld. Execution traces reveal a further trade-off. A higher task score can come with more tool calls, and repeated calls or deliberation can exhaust the context window before the agent delivers a result. Evaluating benchmark-guided post-training requires measuring gains on target tasks, transfer to new tasks and evaluators, and the cost of completing the work.

\subsection{Limitations}

ZGCM-1.5 relies primarily on benchmark-guided supervised fine-tuning. Benchmarks determine which failures we investigate, and selected trajectories determine which behaviors the model learns from. The range of behaviors this process covers depends on what the benchmarks ask and what their environments can verify. In real use, users bring new combinations of tasks, tools, and constraints. They also clarify requirements, correct intermediate decisions, and ask agents to revise their work. The current training pipeline has no ongoing mechanism for learning from those interactions.

\subsection{Future Directions}

The next step for ZGCM is to scale post-training to real-world use. Recurring failures in user interactions can guide the construction of new tasks and environments. User corrections and verifiable task outcomes can inform rewards for reinforcement learning. Each round of deployment can then reveal additional failure modes and provide feedback for the next training round.

A central challenge is to design rewards that reflect whether the agent delivered what the user needed. Task checks can verify some outcomes, while user corrections can reveal requirements an automatic check missed. Held-out real-world tasks can test whether each training round improves task completion and reduces unnecessary tool calls, context use, and rework.

\section{Contributions}
\label{sec:contributions}

\textbf{Project Leads} (alphabetical).
Haoxiang Guan, Jiyan He, Yifei Shen, Xiaoqing Zhang

\textbf{Core Contributors} (alphabetical).
Shuai Chen, Zhangquan Chen, Wenjun Feng, Jinghao Guo, Guang Liang, Xinping Lei, Hao Liu, Shuai Liu, Yuxuan Ren, Jinbo Sun, Chuyang Wei, Yantai Xie, Yanzhi Zhang, Kexin Zhou, Minghang Zhu

\textbf{Contributors} (alphabetical).
Kai Chen, Yitong Duan, Weiyang Jin, Tie-Yan Liu, Duyu Tang, Yu Shi, Zihan Zhang, Shuxin Zheng

\bibliographystyle{assets/plainnat}
\bibliography{references}
\newpage
{\hypersetup{linkcolor=findingborder}
\setcounter{tocdepth}{2}
\setlength{\parskip}{0.4pt}
\fontsize{9.8pt}{12.2pt}\selectfont
\tableofcontents
}

\newpage
\beginappendix
\crefalias{section}{appendix}
\crefalias{subsection}{appendix}
\crefalias{subsubsection}{appendix}
\section{AI4AI Autonomy Rubric and Participant Ratings}
\label{app:ai4ai}

\subsection{Assessment Scope and Interpretation}
We analyze the 14 responses with ratings for all eight dimensions. Respondents are identified as P01--P14 in the order of completed rows in the source workbook; identifiers are held constant across dimensions. Statistics are calculated directly from the rating cells. L1--L5 are encoded as 1--5. The figure reports means and sample standard deviations (denominator $n-1$), together with individual ratings. Percentages use 14 as the denominator within each dimension. The 112 ratings come from 14 participants, each rating eight dimensions.

The scale is ordinal. Means and standard deviations are descriptive summaries and are presented alongside the individual ratings. We do not round means into consensus levels or assign an overall level across dimensions. The responses describe perceived autonomy under this rubric; they do not directly measure output quality, training gains, or productivity.

\paragraph{Autonomy levels.}
L1 (Manual Assistance) assigns planning, decisions, and checking to humans, with AI providing local assistance. L2 (Partial Automation) permits batch execution of fixed human-defined rules. L3 (Conditional Autonomy) permits adaptive routine execution, with human confirmation of consequential changes. L4 (Goal-bounded Autonomy) permits end-to-end planning, execution, verification, and revision within specified objectives and limits. L5 (Continual Self-improvement) adds feedback-driven revision of methods or decision rules across batches, with validation and retention or rollback of updates.

\subsection{Task-Specific Autonomy Criteria}

\subsubsection{Synthesis planning}
\begin{description}
\item[L1] Humans choose capability targets and generation quantities; AI summarizes needs or failure cases.
\item[L2] AI reports gaps using fixed categories and thresholds; humans set objectives, priorities, and quotas.
\item[L3] AI proposes priorities and adjusts quotas within scope; humans confirm new capability targets.
\item[L4] AI diagnoses gaps and revises priorities and quotas within given capability targets and resource limits.
\item[L5] AI updates gap-diagnosis and prioritization strategies across batches using training feedback, validates coverage gains, and retains or rolls back changes.
\end{description}

\subsubsection{Seed selection}
\begin{description}
\item[L1] Humans choose sources; AI assists with retrieval, summaries, and formatting.
\item[L2] AI samples from fixed source lists using predefined rules and proportions.
\item[L3] AI finds candidate sources and adapts sampling; humans confirm authorization, suitability, and consequential changes.
\item[L4] AI searches, compares, and selects permitted sources, checks suitability and coverage, and maintains provenance.
\item[L5] AI evaluates source utility and duplication risk across batches, updates selection and sampling, and retains validated improvements.
\end{description}

\subsubsection{Task construction}
\begin{description}
\item[L1] Humans design task structure and constraints; AI rewrites or generates small sets of variants.
\item[L2] AI generates tasks using fixed prompts and templates and applies predefined filters.
\item[L3] AI revises requests and constraints using solvability, difficulty, and overlap feedback; humans confirm major structural changes.
\item[L4] AI designs task structure and difficulty, generates and revises batches, and checks acceptance criteria within the capability objectives.
\item[L5] AI updates construction strategies and reusable templates using subsequent training and independent evaluation, validates changes, and rolls back ineffective updates.
\end{description}

\subsubsection{Input \& environment construction}
\begin{description}
\item[L1] Humans design file structures, data relationships, and environments; AI fills content or writes local scripts.
\item[L2] AI builds files and environments from fixed schemas and generators, runs predefined checks, and refers exceptions to humans.
\item[L3] AI diagnoses and repairs routine field, reference, and dependency errors; humans confirm major environment changes.
\item[L4] AI constructs task files, data relationships, and executable environments, verifies consistency and reproducibility, and repairs routine failures.
\item[L5] AI updates generators and repair methods from historical failures, validates consistency and reuse, and maintains reversible versions.
\end{description}

\subsubsection{Solution generation}
\begin{description}
\item[L1] Humans specify models, tools, and solution steps; AI generates a single solution or executes local steps.
\item[L2] AI uses fixed models, tools, and sampling budgets and retains results under predefined success conditions.
\item[L3] AI chooses retries, tools, and solution paths from failure feedback; humans confirm budget increases or major strategy changes.
\item[L4] AI selects models, tools, and solution strategies within budget, verifies outputs, repairs failures, and retains execution records.
\item[L5] AI improves solution and sampling strategies using cross-task success, cost, and training gains, validates improvements, and retains reusable experience.
\end{description}

\subsubsection{Quality verification}
\begin{description}
\item[L1] Humans set quality standards, inspect samples, and decide retention; AI assists with local checks.
\item[L2] AI applies fixed checks, scorers, and thresholds without changing validation methods or standards.
\item[L3] AI investigates defects, adds checks, and selects revision, regeneration, or rejection; humans confirm consequential standard changes.
\item[L4] AI organizes validation, identifies defects, and decides revision, regeneration, or rejection under specified quality requirements, retaining decision evidence.
\item[L5] AI improves validation from later errors and misfiltering cases, checks false-acceptance and false-rejection changes, and retains or rolls back versions.
\end{description}

\subsubsection{Deduplication \& decontamination}
\begin{description}
\item[L1] Humans define comparison sets, similarity criteria, and actions; AI finds duplicate fragments.
\item[L2] AI applies fixed comparison libraries, hashes, and similarity thresholds.
\item[L3] AI combines text, inputs, and task structure to detect near-duplicates and handles clear cases; humans review borderline cases and rule changes.
\item[L4] AI detects, reviews, and excludes near-duplicates within fixed contamination definitions and evaluation-isolation boundaries, including associated samples.
\item[L5] AI updates detection methods from newly found leakage and misclassifications, rechecks historical data, and validates changes while keeping evaluation-isolation boundaries fixed.
\end{description}

\subsubsection{Data mixture \& feedback optimization}
\begin{description}
\item[L1] Humans decide quantities, mixtures, next steps, and stopping; AI summarizes results.
\item[L2] AI assembles data using fixed quotas, weights, and stopping rules.
\item[L3] AI adjusts local sampling and generation parameters from validation feedback; humans confirm major mixture or scale changes.
\item[L4] AI arranges mixtures and feedback experiments within objectives and budget and adjusts generation and stopping using gains, coverage, and cost.
\item[L5] AI learns relationships between mixtures and training gains across batches and updates generation, mixing, and stopping strategies, retaining or rolling back changes after controlled validation.
\end{description}

\subsection{Individual Participant Ratings}
Table~\ref{tab:ai4ai-individual} reports all 14 participants' ratings, using the same task order as Figure~\ref{fig:ai4ai-ratings}. Participant identifiers remain fixed across tasks.

\begin{table*}[!htbp]
\centering\footnotesize
\setlength{\tabcolsep}{3.2pt}
\renewcommand{\arraystretch}{1.22}
\caption{Individual assessments of autonomy in synthetic data construction. Columns P01--P14 identify participants; darker shading indicates higher rated autonomy levels under the task-specific criteria above.}
\label{tab:ai4ai-individual}
\begingroup
\def\LvII{\cellcolor{tblL2}L2}
\def\LvIII{\cellcolor{tblL3}L3}
\def\LvIV{\cellcolor{tblL4}\tbest{L4}}
\def\LvV{\cellcolor{tblL5}\tbest{L5}}
\begin{NiceTabularX}{\textwidth}{@{} >{\raggedright\arraybackslash}p{4.8cm} | *{14}{X[c]} @{}}
\toprule
\thead{Dimension} & \thead{P01} & \thead{P02} & \thead{P03} & \thead{P04} & \thead{P05} & \thead{P06} & \thead{P07} & \thead{P08} & \thead{P09} & \thead{P10} & \thead{P11} & \thead{P12} & \thead{P13} & \thead{P14} \\
\midrule
Synthesis planning & \LvII & \LvII & \LvII & \LvIII & \LvII & \LvII & \LvII & \LvII & \LvII & \LvII & \LvIII & \LvII & \LvII & \LvIII \\
Seed selection & \LvIII & \LvIII & \LvIII & \LvIII & \LvIII & \LvIV & \LvIV & \LvIII & \LvIII & \LvIII & \LvII & \LvIV & \LvIII & \LvII \\
Task construction & \LvIV & \LvIV & \LvIV & \LvIII & \LvIII & \LvIV & \LvIV & \LvIV & \LvIV & \LvIII & \LvIII & \LvIV & \LvIV & \LvIII \\
Input \& environment construction & \LvIV & \LvIV & \LvIV & \LvIV & \LvIV & \LvIV & \LvIII & \LvIV & \LvIV & \LvIV & \LvIV & \LvIV & \LvIV & \LvIII \\
Solution generation & \LvV & \LvIV & \LvIV & \LvV & \LvIV & \LvIII & \LvV & \LvIV & \LvIV & \LvIII & \LvIII & \LvIV & \LvIV & \LvIII \\
Quality verification & \LvIV & \LvIII & \LvIV & \LvIII & \LvIII & \LvIII & \LvIV & \LvIII & \LvIV & \LvIV & \LvIII & \LvIV & \LvIII & \LvIV \\
Deduplication \& decontamination & \LvV & \LvII & \LvV & \LvV & \LvIII & \LvII & \LvV & \LvIV & \LvV & \LvIV & \LvIV & \LvIII & \LvII & \LvII \\
Data mixture \& feedback optimization & \LvIV & \LvIII & \LvII & \LvIV & \LvIII & \LvII & \LvII & \LvII & \LvII & \LvII & \LvII & \LvII & \LvIII & \LvIII \\
\bottomrule
\end{NiceTabularX}
\endgroup
\end{table*}

\section{Detailed Task and Trajectory Generation for Benchmarks}
\label{app:benchmarks}
The training datasets use trajectories from newly constructed tasks. We exclude original benchmark trajectories and samples identified as contaminated during overlap review.

\subsection{APEX-Agents}
\label{app:apex_agents}

We use text-solvable tasks from APEX-Agents \citep{apexagents} as references to construct new tasks that target similar skills. We rewrite the instructions, change selection criteria or scenario parameters, and update the relevant materials. The new tasks retain the retrieval, data linking, analysis, calculation, and output requirements of the source tasks. Reference answers are recomputed from the revised questions and materials.

\paragraph{Task construction.}
For each source task, we read the question, input materials, and rubric. We identify the entity roles, data relationships, selection criteria, time ranges, units, calculations, and required outputs. We also outline the operations needed to complete the task. A business analysis task, for example, may require finding files, identifying join keys, filtering records, computing grouped statistics, and reporting the results. These requirements guide the construction of the new question.

We then rewrite the business context and instructions and adjust the selection criteria, scenario assumptions, or planning horizon. Changes are chosen for each task, with checks on how they affect the selected records, rankings, threshold decisions, and calculations. The new question preserves the required retrieval and reasoning steps. When the source question does not specify an exact file location, the solver must still locate the relevant materials. Intermediate results are left for the solver to derive.

\paragraph{Material updates and validation.}
We revise the entities, numerical values, and file references together across the question and input materials. For editable files, we update the affected formulas, column names, file paths, and references. When a revised fact appears in several places, such as a workbook, an email, a PDF, or an image, we check that the task presents consistent values across the affected materials.

After these changes, we recompute the reference answer from the final materials and update the corresponding entities, values, and output requirements in the rubric. Validation scripts read the revised files directly and check data relationships, units, filtering results, and numerical precision. If the source question, reference answer, and rubric conflict, we clarify the evaluation objective, revise the question, and recompute the answer. Construction is paused when the task remains ambiguous.

\paragraph{Example.}
A BBDC peer valuation task asks the solver to exclude a set of named companies and peers above an assets-under-management threshold. The solver computes the 25th percentile, median, and 75th percentile of the remaining peers' price-to-NAV, price-to-earnings, and price-to-sales multiples. The solver applies these multiples to BBDC's financial figures and averages the resulting estimates to obtain equity value and upside under bear, base, and bull scenarios.

The variant changes the peer-selection threshold and replaces the financial values used in the calculation. The revised workbook and email attachment provide the inputs for the new scenario. The solver must select the eligible peers, rank their valuation multiples, and recompute the valuation under each scenario. We recompute the reference answer from the revised inputs and update the corresponding rubric items.

\paragraph{Overlap checks and answer isolation.}
We compare the source and revised questions using \texttt{SequenceMatcher} with \texttt{autojunk=False} and record the resulting character-sequence similarity as a diagnostic of text reuse alongside explicit checks on changes to question conditions, entities, input materials, and recomputed reference answers. Rather than relying on a fixed text-similarity cutoff, we verify substantive changes to task inputs and answers through consistency validation and manual inspection. These checks are limited to source--variant comparisons and consistency validation.

Reference answers, internal grading materials, and review records are kept separate from the solver's environment. The solver receives the question and its initial materials, while answer files and validation records remain in a separate location. Each variant retains its source-task identifier, change records, and file hashes so that the question, materials, and reference answer can be traced to the same version.

\paragraph{Trajectory collection and filtering.}
We collect rollouts on constructed tasks using Qwen3.8-27B and Qwen3.8-Flash. Each rollout starts in a fresh container loaded with the task's saved initial environment. The model receives the task instructions, tools, and input materials. Reference answers, grading rubrics, review records, and previous trajectories are kept outside the solver's inputs.

After execution, we evaluate the outputs and final environment state using the task's updated verifiers. We retain rollouts that complete normally, contain no execution errors or faults, and pass every verifier with full credit. When several trajectories qualify, we favor shorter runs by full tokenized training length. We retain fewer trajectories for variants of source tasks that Qwen3.8-27B consistently completes with full credit. The selected records preserve the model's reasoning, tool calls, tool responses, and final answer in their original order.

\subsection{AutomationBench}
\label{app:automation}

We use the original AutomationBench \citep{automationbench} tasks as seeds for new training tasks. We give more variants to seeds that DeepSeek-V4.1-Flash \citep{deepseek2026v41flash} solved and Qwen3.8-27B failed in a fixed pair of single-sample baseline runs.\footnote{We use the frozen DeepSeek official r1 and Qwen sample0 results for variant allocation. Their output caps were 262,144 and 32,768 tokens, respectively. The allocation uses results from runs with unequal output budgets.} Candidates proceed to trajectory collection after simulator validation.

\paragraph{Building task variants.}
Each task consists of a user request, an initial state in a simulated business environment, and grading checks. We review each original task and its existing variants in a single authoring session. We identify the evidence needed to solve the task, the decisions it requires, and the actions that follow from those decisions. We preserve the source task's allowed tool set, core workflow dependencies, and key constraints while revising business evidence, entities, numerical values, and expected outcomes. We update the request, grading checks, and reference solution accordingly.

For example, a task may ask the solver to report the five suppliers with the highest spending and cancel one supplier's renewal under a company policy. To construct a variant, we replace the budget table, suppliers, spending amounts, and policy email. We set the new amounts so that the supplier subject to cancellation ranks among the top five. Solving the variant requires reading the revised budget and policy, identifying the five suppliers, and canceling the relevant renewal.

The contact-matching task \texttt{p0667} provides a concrete example of environment revision. We rewrite the subjects and bodies of 66 emails, update background contacts and accounts, and replace 226 identifiers across emails, threads, contacts, and accounts. We also update the corresponding references in the environment, grading checks, and reference solution. The resulting task asks the solver to use email and CRM records to identify the one complete match among six similar candidates, account for an older policy and a misleading message, and preserve a protected note.

\paragraph{Validating tasks.}
We execute a reference solution through the simulator's native API. The solution retrieves the relevant records, reads the evidence, performs the required calculations, and carries out the requested actions. To test the grader, we introduce errors into the correct final state, such as changing the recipient, omitting a supplier from the report, or overwriting a protected note, and check that each modified outcome is rejected. We also check that the allowed tools can retrieve the required resources and that references between records resolve correctly.

\paragraph{Collecting training trajectories.}
We collect trajectories on validated variants using DeepSeek-V4.1-Flash and Qwen3.8-Max. The solver receives the variant's request, simulated environment, and allowed tools. Its context excludes the original task, reference solution, hidden grading checks, and authoring records. We retain runs that pass the applicable grading checks and include a complete record of tool calls and responses.

\paragraph{Selecting training trajectories.}
We select successful, structurally valid runs to cover a range of derived tasks. Within each task, we prefer Qwen3.8-Max trajectories, then fewer assistant turns and shorter token sequences. Content-overlap audits guide targeted task revisions, including the contact-matching example above.

\paragraph{Content-overlap review.}
We compare each variant's request with all original requests and flag a variant if its normalized request matches an original exactly or shares a sequence of 13 consecutive words with any original request. We also flag a variant if its full initial state is identical to its source task's; the word-order similarity between their requests is at least $0.50$; the 5-gram Jaccard similarity between their environment texts is at least $0.10$; or its initial state retains a record identifier specific to the source task, excluding predefined generic technical and role identifiers.

We review flagged variants for content reuse and exclude trajectories from variants identified as contaminated. We retain source-family identifiers for the derived tasks.

\subsection{BioMysteryBench}
\label{app:biomystery}

We examine model failures on BioMysteryBench \citep{biomysterybench} to identify biological data-analysis skills to target, then construct training tasks using real data. The tasks cover sequence analysis, expression and phenotype analysis, sample relationships and quality control, genomic variation, epigenomics, and quantitative analysis.

When adapting a source task, we preserve its key analysis steps and change the biological object, input data, or question. We establish the answer from the new task's data and analysis requirements. The following examples illustrate this process for sample grouping, species identification, and editing-fraction estimation.

\paragraph{Replacing the input data.}
Suppose a source task provides six sets of RNA-seq files and asks which belong to the same technical group. The solver inspects the files, computes features that capture relationships between samples, and infers the groups. To construct a new task, we select a different set of real sequencing libraries, remove labels that disclose group membership, and establish the correct grouping for the selected libraries. The new task requires the solver to process these files, compute sample relationships, and infer their grouping.

\paragraph{Changing the biological object.}
For species identification from a genome assembly, we retain the analysis workflow: inspect the sequence, identify marker sequences, compare reference genomes, and determine the species. We replace the original assembly with another real assembly from a different biological sample. We verify the new assembly's provenance and establish its species using sequence and reference evidence. Source records are used to check sample identity when selecting the replacement assembly.

\paragraph{Changing the analysis question.}
For editing-fraction estimation, we can change the analysis target when the real data support the new question. For example, a source task may ask for the fraction of reads containing an edit anywhere in the amplicon, while the new task asks for the fraction containing an edit within a specified window. We define the window, the reads included in the denominator, and the rounding rule, then calculate the answer under these criteria. The solver examines the reads and counts changes that qualify within the specified window. For tasks that share reads, we record their source relationships and recompute the target window, denominator, and reference answer independently so that original benchmark answers are not reused.

\paragraph{Defining the required analysis steps.}
We specify the analysis steps targeted by each task before selecting its data. A sample-relationship task provides raw RNA-seq files and requires file processing, feature computation, and group inference. An organ-identification task provides a real single-cell expression matrix and requires the solver to read the matrix and combine evidence from multiple marker-gene groups. These requirements guide the choice of input data and the formulation of the question.

\paragraph{Construction and review.}
A tool-using author agent selects real data, writes the task, performs the required analyses, and retains evidence supporting the answer. Each task records its data sources, samples or observation ranges, and transformations such as filtering, format conversion, and anonymization. The author checks whether the available controls and replicates support the question and adjusts the data source or question accordingly.

Each candidate undergoes a separate reviewer-model call that checks consistency among the instructions, data, and answer. For an editing-fraction task, the reviewer checks the specified window and denominator against the author's calculation. For a sample-grouping task, the reviewer checks whether public labels disclose group membership. The author revises identified problems, and the affected components are reviewed again. Each approval is linked to the reviewed task version.

\paragraph{Collecting training trajectories.}
Approved tasks are frozen before solver execution. The solver receives the instructions, public data, and permitted tools; author answers and review records remain outside its context. Each task allows at most four attempts across versions, with execution stopping after a correct solution. We retain correct, complete execution trajectories and link them to their task versions and grading results for training.

\subsection{DeepSWE}
\label{sec:deepswe}

We use DeepSWE \citep{deepswe} tasks successfully solved by the teacher to construct new feature-development tasks in the same repositories and at the same base commits. Each new task includes instructions, a reference implementation, tests, and a runtime environment. The teacher solves the new task independently, and we select trajectories based on test results. Training uses only trajectories from the new tasks. Original instructions, reference patches, and teacher solutions are used for task analysis and construction. Because the new feature tasks share the same repository snapshots, DeepSWE results should be interpreted alongside out-of-distribution evaluations on distinct repositories such as SWE-bench Pro.

\paragraph{Task analysis and construction.}
We read the original instructions, reference patch, tests, and teacher solution to identify the interfaces, code changes, and operations involved. We then design a new feature-development task in the same repository.

For example, in Narwhals, we construct an expanding-method suite covering sum, mean, variance, and standard deviation. The task requires expression and series interfaces, implementations across backends, and handling of null values and window semantics.

The instructions specify the feature's purpose, public interfaces, inputs and outputs, edge cases, and submission requirements. Required APIs, command-line flags, and data formats are stated explicitly. The solver chooses the internal file organization, classes, and storage structures. Each new task retains the original base commit and environment and records its source task.

\paragraph{Task validation.}
We write a reference implementation and tests for each new task. New-feature tests must fail on the base code and pass with the reference implementation. Existing regression tests must continue to pass. Tests check behavior through the command line or public APIs. For persistent data, for example, tests write records and then check them through queries, exports, and import--export round trips.

The teacher then solves the task using only the new instructions and base repository, without access to the new reference implementation. We inspect execution records and test results to distinguish implementation errors, environment failures, and constraints introduced by tests but absent from the instructions. Tests that depend on private files, internal classes, or unspecified storage formats are revised to check behavior through public interfaces.

\paragraph{Example: From scan caching to an annotation notebook.}
The original Bandit task asks for incremental scan caching. The program must reuse scan results for unchanged files and include analysis options and profiles in cache keys. It must also support forced rescans, cache integrity checks, invalidation statistics, prewarming, clearing, import and export, and age-based cleanup.

We construct a persistent annotation-notebook task in the same repository to store human review notes. Each note has an ID, target path, author, body, tags, creation time, and revision history. The task requires command-line interfaces for adding, listing, viewing, amending, and deleting notes. Amendments must preserve earlier versions, queries must support tag filters, and imports must handle ID conflicts and check format versions.

For example, a user can add a review note for a file, revise its body, and later inspect the earlier version. The user can also find notes by tag, export them, and import them again. These operations require note storage, revision tracking, queries, and import-conflict handling, integrated with the existing command-line and configuration systems.

During development, independent solving exposed tests that depended on the reference implementation's internal structure. We revised these tests to check results through public interfaces. The independent solution then passed all 64 new-feature tests and 274 regression tests, and the candidate passed acceptance checks.

\paragraph{Candidate acceptance.}
We screen candidate tasks using test results, instruction checks, and trajectory statistics.

Solution quality is assessed using new-feature and regression test results. The instruction check first removes command-line flags, then counts suspected internal paths, module names, class names, and other implementation identifiers to obtain a score $S$. The candidate must satisfy
\[
S_{\mathrm{new}}
\leq S_{\mathrm{source}}+\max(2,S_{\mathrm{source}}).
\]

We compare the candidate and source teacher trajectories by step count, added and deleted patch lines, and tool-use proportions. The candidate-to-source step ratio must lie in $[0.30, 2.8]$, and the patch-line ratio in $[0.3, 3.0]$. Tool calls are grouped into reading, searching, editing, testing, code execution, file and Git operations, and other actions. The $L_1$ distance between the two tool-use distributions must not exceed $0.70$.

\paragraph{Trajectory collection and filtering.}
The teacher completes new tasks in a fixed environment, recording instruction reading, code search, edits, tests, and repairs. Trajectory filtering retains fully passing solutions and partial solutions with a new-feature test pass rate of at least $0.80$ and a regression test pass rate of at least $0.99$.

Training samples are built from the full interaction records. For long trajectories with context compaction, we reconstruct each stage from the context the model actually received and create separate summary-training samples. Training and validation data are split by task ID, keeping all context windows and summary samples from the same task in one split.

\subsection{FrontierFinance}
\label{sec:FrontierFinance}

\paragraph{Task construction.}
We construct new financial research tasks from the public questions and rubrics in FrontierFinance \citep{frontierfinance}. For each source task, the generator identifies the research objective, required coverage, and evaluation criteria. It then selects a different company, product, event, or reporting period, retrieves public sources, and writes a new question and rubric. The source task guides the task structure and skill requirements, and the retrieved evidence supplies the factual content.

For example, one source question asks what Intuit has said about its Intuit Enterprise Suite (IES). We construct a new question: ``As of September 30, 2024, what statements has Microsoft made about its new Copilot+ PC category?'' The new task requires finding and summarizing Microsoft's statements about the product category. The solver consults product announcements, developer materials, and earnings calls to identify hardware and chip partners, Windows AI features, and claims about NPU computing power and performance.

We build the new rubric from Microsoft's public materials, with criteria covering product features, partnerships, and quantitative claims. Each factual criterion is linked to a quotation from a retrieved source. The generator also reviews the source rubric's coverage and records why any inapplicable criteria are omitted.

\paragraph{Decontamination.}
During generation, we change the subject, event, or reporting period and collect public evidence for the resulting question. We rebuild the factual criteria from this evidence. In the Copilot+ PC example, the new company and product determine the announcements, technical materials, and financial disclosures used to construct the task.

Before training, we exclude solution trajectories for the original benchmark questions and remove synthetic samples identified as having high overlap through overlap checks. The training set contains the remaining synthetic tasks and their solution trajectories.

For trajectory collection, the solver receives the new question and its cutoff date and retrieves information independently. The author's rubric, evidence package, and drafts remain outside the solver context.

\subsection{GDPval}
\label{app:gdpval}

We construct new training tasks from GDPval \citep{patwardhan2025gdpval} seeds using specific errors made by the student on the original tasks. The process consists of failure analysis, task construction, independent review, teacher rollouts, and trajectory filtering. New tasks use different materials while retaining the conditions associated with the original error.

\paragraph{Seed selection and failure analysis.}
We select candidate seeds through pairwise comparisons between the student and teacher on the original tasks. We inspect the instructions, input materials, execution traces, and final deliverables to identify verifiable student errors that the teacher handled correctly. The analysis records where each error occurred, the correct treatment, and the task conditions that prompted it. Examples include inventing details when information is missing, overlooking a requirement in an attachment, and changing the meaning of a source during summarization.

We construct variants for errors in facts, calculations, document reading, rule application, and compliance with explicit format requirements. For format errors, compliance is checked directly from the deliverable. Seed selection requires a verifiable error and evidence of correct handling by the teacher.

\paragraph{Task construction and review.}
New tasks retain the occupation, deliverable type, input format, and conditions associated with the error. We change the organizations, people, locations, dates, numbers, and specific facts, including across variants from the same seed. The instructions present the task without identifying the target error or providing advice about it. For example, a task targeting the treatment of missing information retains a similar information gap. A task targeting document reading uses a similarly complex attachment. We resolve unrelated ambiguities that obstruct completion.

Scripts generate new attachments in a network-disabled sandbox that mounts only the current task directory. The reference answer records source URLs and supporting quotations for external facts, and derived values are computed programmatically. Each task includes a reference answer and a rubric with criteria addressing the target error.

An independent review checks facts, calculations, answerability, agreement between the rubric and reference answer, and answer disclosure or hints in the instructions and attachments. Identified problems are revised and reviewed again. Changes to the inputs create a new task version with its own trajectories.

\paragraph{Example 1: Preserving the meaning of scientific evidence.}
The first example is a science editorial task. The original task asks for a short, fact-based editorial with links for verification. A source read by the student describes antimicrobial resistance as being ``associated with nearly five million deaths,'' which the deliverable changes to ``kills nearly five million people each year.'' The student retains the number but changes association to direct causation. Later revisions check numerical wording, links, and length while leaving this change in meaning unresolved.

We construct a new editorial task for a different publication and issue date, focused on the association between plastic particles in carotid plaques and subsequent cardiovascular events. The task asks for a short, persuasive editorial supported by sources, leaving the solver to determine how to describe the evidence and its limitations.

The teacher reads the paper and news reports, excludes a source published after the issue date, and describes the finding as an association. It states that the study cannot establish causation and retains details about the study population, composite endpoint, and limitations. The trajectory passes the target-error check and the fabrication and correctness audits. The new task exercises the same skill using a different study, population, set of results, and editorial context.

\paragraph{Example 2: Following an explicit table format.}
The second example concerns an explicit format requirement. The original task asks for an asset-allocation table with separate columns for underweight, neutral, and overweight views. The student includes the required assets but combines the three columns into a single rating column to save space.

The new task uses a fictional Australian education foundation and a newly generated list of entries. It supplies previous-period views and definitions to resolve missing information unrelated to the format error. It retains the dense table and the requirement for three separate view columns.

The teacher creates three separate subcolumns under a grouped header and places one X in the appropriate column of each row. The output passes the column-structure check and both audits. The target-error check assesses the requested table structure; individual investment judgments are not exhaustively verified.

For both examples, we assess the teacher's completion of the new task. The student is not rerun on these variants.

\paragraph{Teacher rollouts and trajectory filtering.}
The teacher completes each new task in the tool environment used for evaluation. Its context excludes the failure analysis, reference answer, and rubric. We check that the run completes normally, that the required deliverables are present and readable, and that tool-access records pass the benchmark-access checks described below.

The target-error check uses the failure analysis, reference answer, relevant rubric criteria, and teacher deliverables to identify major recurrences of the target error. We then run fabrication and correctness audits to check support for numbers, entities, and sources, and to identify substantive logical or functional errors. Each audit uses a single model pass, primarily over extracted deliverable text.

Trajectory selection uses these checks and audits rather than a threshold on the total rubric score. The rubric remains outside the training input. We retain complete trajectories, enforce a context limit of 262,144 tokens, remove duplicates, and cap the number of trajectories per seed family.

We also construct consolidation tasks from seeds on which the student performs well. These tasks use new materials and the student's own accepted trajectories to reinforce existing skills. They follow the source task's requirements without introducing a target failure.

\paragraph{Decontamination and overlap checks.}
New inputs use different entities and facts, rewritten instructions, and attachments generated from scratch. Original GDPval rollouts support failure analysis, while training trajectories come from the newly constructed tasks.

We scan complete trajectories and tool-access records for access to public benchmark materials. We reject trajectories containing specified GDPval dataset mirror links, as well as those that fetch URLs containing benchmark task identifiers or pages on known mirror sites. These checks precede the fabrication and correctness audits. During evaluation, we inspect tool-access records and exclude wins that trigger the same benchmark-access rules.

We split training and held-out synthetic tasks by their original seed, keeping all variants of a seed in the same split. Both synthetic splits are constructed from GDPval seeds; the held-out split measures performance on variants from seeds excluded from synthetic training.

Before final cleaning, we check candidate trajectories for overlap. We compare attachments against GDPval reference files and human deliverables for byte-level identity, and measure word-level 5-gram overlap in task instructions and attachment text. We find no byte-identical attachments and no attachment-generation scripts that read the original GDPval directory. The text checks identify early tasks that retain substantial source wording, and we remove these high-overlap tasks from the final training data.

The resulting dataset consists of new tasks constructed from GDPval failure analyses. Evaluation on the original benchmark measures performance after training on these related tasks.

\subsection{NL2Repo}
\label{sec:nl2repo}

We use the 104 tasks in NL2Repo \citep{nl2repo} as references to construct repository-level implementation tasks from other Python repositories. The new tasks target related capabilities through different interfaces, module interactions, and implementations. Training trajectories come from the newly constructed tasks; original benchmark reference solutions and trajectories are excluded.

\paragraph{Task selection and construction.}
For each original task, we examine its purpose, core objects, inputs and outputs, interfaces, state management, and dependencies. We identify the code supplied in the task description and the implementation work assigned to the solver. We then select candidate repositories with related product purposes and core functionality. We use the base student and teacher models' scores on the original tasks to allocate construction effort, assigning more candidates to tasks where the student performs poorly and the teacher shows some ability to solve them.

Each candidate is pinned to a specific commit. We inspect its source code, documentation, dependencies, and native tests. The new task covers the candidate's complete first-party functionality, including its main interfaces, support modules, state interactions, and resource lifecycle. Third-party dependencies, such as database engines, remain available in the environment. The candidate's own product scope determines the breadth of the task.

The original task guides the structure and level of detail of the new specification. The candidate repository supplies the functional requirements. Using its source and documentation, the author describes module responsibilities, function signatures, arguments, return values, exceptions, and usage examples. Where appropriate, the author also supplies supporting code. We review which functionality this code completes and select tasks that leave substantial algorithmic work, cross-module state management, and dependency integration to the solver.

\paragraph{Construction example.}
Starting from the \texttt{records} task, we select \texttt{pudo/dataset} to construct a new database-library task. Both libraries provide convenient access to relational databases. The original task centers on SQL execution, result objects represented by \texttt{Record} and \texttt{RecordCollection}, and result export through Tablib. The new task centers on coordination between \texttt{Database} and \texttt{Table}, with mapping-based reads and writes, automatic table and column creation, type inference, filtering, upserts, and batch operations.

The solver must infer column types from inserted values, update the schema when tables or columns are missing, and keep cached table metadata consistent with the database. It must manage connections and nested transactions, including commits, rollbacks, exception propagation, and resource cleanup. Batch operations require queues, flushing, callbacks, and context-exit behavior. The implementation integrates these components with SQLAlchemy and Alembic. Its scope follows \texttt{dataset}'s functionality, excluding the Tablib export and SQL-file command-line features of the original task.

\paragraph{Validation and trajectory collection.}
The reference program uses the candidate's pinned upstream implementation and its required resources. We record the locations, reasons, and effects of compatibility changes. We preferentially reuse native tests and fixtures, adapt them where needed, and add checks for important behavior. The author revises the specification, reference program, and test environment within the same session using validation feedback. A separate validation process checks installation, imports, reference tests, and agreement between the specification and tests. Checks for exact outputs and exceptions are grounded in the documented interface.

After validation, the teacher model solves the task under a fixed OpenHands \citep{wang2025openhands} environment and execution protocol. It receives the public specification, permitted supporting materials, and runtime instructions. The private reference program and hidden tests remain outside its context. Each task receives one formal solution attempt, with hidden-test results used for assessment after the attempt.

We retain tool interactions, code changes, and test results, and record task validity separately from solution quality. For the \texttt{dataset} task, the reference implementation passes all 22 test nodes, and the teacher's implementation passes 20. We record these as the reference-validation and teacher-solution results, respectively. Training inclusion is determined by the final trajectory-selection rule.

\paragraph{Decontamination.}
We check repository identities and provenance against all registered original target repositories. Repository URLs are normalized for format, case, trailing slashes, and the \texttt{.git} suffix, with known migrations and aliases included in the comparison. We exclude original targets and renamed or relocated versions of the same product.

For forks and claimed independent reimplementations, we review provenance and implementation differences to determine whether they qualify as distinct task sources. We also check duplicates within the constructed set, treating task identifiers associated with the same repository and commit as a single source.

\subsection{SkillsBench}
\label{app:skills}

We construct training tasks from SkillsBench \citep{skillsbench} using the target model's observed failures to allocate generation effort. New tasks preserve the core skills and reasoning steps of their source tasks while changing the inputs, queries, or constraints. We validate each task and its verifier, collect successful trajectories, and conduct three rounds of overlap review. The final training set contains quality-checked trajectories from retained synthetic tasks.

\paragraph{Task selection and construction.}
We run DeepSeek-V4.1-Flash \citep{deepseek2026v41flash} on each of the 87 original tasks for three independent attempts. Tasks with at least one full-score attempt serve as sources for generation. We then allocate generation quotas using one attempt per task by the target model, Qwen3.8-27B. We generate variants for both successful and failed tasks, with more variants for observed failures.

Kimi K3 \citep{kimi2026k3} constructs candidates from the source instructions, inputs, skills, environment, and reference implementation. We validate the candidates before collecting trajectories. Each task includes instructions, inputs, an environment configuration, a reference solution, and a verifier. We require changes to the inputs or execution that retain the source task's main reasoning steps and require analysis, computation, search, or diagnosis.

\paragraph{Task variation and an illustrative example.}
For a code repair task with several interacting bugs, a variant can change the surrounding implementation, bug locations, and interactions while preserving the need to diagnose multiple faults. The solver reads the revised implementation, traces data flow, reasons about dependencies between errors, and develops and tests a repair.

We assess such variants by examining the applicability of the original patch and the diagnosis required by the revised code. Reviewers inspect which parts of the source solution remain reusable, which faults require new reasoning, and whether the verifier tests the revised behavior. Variants that can be solved by mechanically substituting names or constants in the original patch are excluded.

For data analysis tasks, we change the analysis objects, constraints, or queries and inspect the resulting computation. Reviewers trace how the revised inputs pass through preprocessing and analysis, identify reusable intermediate results, and determine the additional work needed to answer the new question. This assessment uses the implementation and reference solution alongside the task description.

\paragraph{Task validation and trajectory collection.}
Before collecting trajectories, we check that the reference solution completes the task within the specified environment and budget. We test the verifier with empty outputs, targeted incorrect outputs, and alternative correct implementations to assess its coverage of the required behavior. GPT-6 Astra \citep{openai2026gpt6astra} reviews reference solutions, verifiers, and tasks with repeated failures, identifying environment failures, task defects, and model errors. Revised tasks are validated again, and their versions and associated records are preserved.

We collect successful trajectories using Qwen3.8-27B, followed by Qwen3.8-Flash and DeepSeek-V4.1-Flash for tasks without an accepted trajectory. Each retained trajectory must pass the verifier, terminate normally, include complete tool-use records, and retain the main problem-solving steps. Task overlap and trajectory quality are assessed separately, and training examples must pass both checks.

\paragraph{Decontamination through paired review.}
We compare each generated task with its source task. The review package contains their instructions, input file lists, available file hashes, source code differences, reference solutions, verifiers, container configurations, and initialization scripts. Reviewers assess input overlap, reuse of specific answers or patches, and the additional work required by the generated task. Each judgment cites checkable file paths and implementation details. Reviewers record unread files, missing hashes, and truncated code, and exclude tasks with unresolved gaps in essential evidence.

Reviewers also trace the changes through execution and verification. They check which input files the program reads, whether preprocessing preserves the intended changes, and whether the verifier enforces revised constraints. For code repair tasks, they examine whether the original patch still applies and identify the diagnosis and repair work required by the variant.

Decontamination consists of three rounds. First, Qwen3.8-Flash reviews all generated tasks and returns a judgment, confidence level, supporting evidence, and unresolved questions. Second, provisionally retained tasks receive a separate review focused on reusable answers or patches, ineffective changes, and mechanical post-processing. This reviewer does not see the earlier judgment. Third, DeepSeek-V4.1-Flash independently reviews tasks that pass both Qwen rounds, with both earlier judgments withheld.

We retain a task when all three rounds support a substantive difference with at least medium confidence and no unresolved critical questions. Tasks with high overlap, conflicting judgments, or insufficient evidence are excluded. Scripts verify model identifiers, result structure, cited paths, and review coverage. Failed requests and missing results are treated as incomplete reviews.

The final training set uses quality-checked successful trajectories from synthetic tasks retained after all three reviews and excludes trajectories from the original benchmark.

The overlap review operates on source--variant pairs using the available files and implementations. Comparisons against other benchmark tasks and exhaustive comparisons among generated tasks are outside its scope.   

\subsection{SWE-Atlas-QnA}
\label{app:swe_atlas}

SWE Atlas Codebase QnA \citep{sweatlas} contains 124 questions across 11 repositories. We used the original questions and grading criteria to map the behaviors and facts covered in each repository, then constructed new questions at the same repository commits. Because these questions share the same repository commits while targeting distinct files and code mechanisms, SWE Atlas QnA results should likewise be interpreted alongside out-of-distribution coding evaluations.

\paragraph{Constructing questions about additional code behaviors.}
For each repository, we listed the features and key facts covered by the original questions. We then enumerated the implementation files at the benchmark commit, excluding third-party dependencies and generated files. In each round, we selected up to five previously unexamined files per repository, drawing from different modules where possible.

The authoring model read the selected code and proposed questions about specific behaviors, such as configuration precedence, state changes after a failure, and branch selection when several conditions hold. Each candidate included the relevant code locations and a plan for testing the behavior at runtime.

\paragraph{Checking textual overlap.}
We compared each candidate's question text with the original question texts using Python's \texttt{SequenceMatcher}. Let $M$ denote the total number of characters in the matching blocks and $L_1$ and $L_2$ the lengths of the two questions. The similarity score is $2M/(L_1+L_2)$. We rejected candidates with a score above $0.66$ against any original question.

\paragraph{Checking semantic overlap.}
Candidates that passed the text check were compared with the original questions and grading criteria in the same repository. We rejected candidates covering the same code mechanism, failure scenario, or key facts. For example, an early Scapy candidate asked about DNS compression-pointer decoding. The original grading criteria already covered the facts needed to answer it, so the candidate was rejected.

We also compared each candidate with previously accepted questions and their grading criteria in the same repository to identify duplicates across generation rounds.

\paragraph{Example.}
An original Calypso question asks how the Reader starts and loads its data. At the same commit, we constructed a question about media format detection: what does the detector return when an object has a string-valued \texttt{nodeName} together with shortcode and MIME attributes?

The solver must trace the checks in the media serialization module and identify the first branch that returns. We ran a probe with an input satisfying these conditions and confirmed that the detector returns \texttt{DOM}.

\paragraph{Verifying answers and grading criteria.}
For candidates that passed the overlap checks, we ran targeted probes in the pinned repository environment. We used the source code and observed results to write reference answers and grading criteria. A separate review checked the question's coverage against existing questions, the source evidence for the answer, the probe's relevance to the requested behavior, and agreement between the question and grading criteria.

\subsection{Terminal-Bench}
\label{app:terminal}

We use Terminal-Bench \citep{terminalbench} tasks as references to construct new terminal tasks with related capability requirements and different inputs, information dependencies, and processing steps. Construction covers the complete task package: instructions, input materials, execution environment, reference solution, and validator. We expand and recombine steps within a source task into a coherent workflow.

\paragraph{Task analysis and construction.}
For each source task, we examine its instructions, input assets, initial environment, reference solution, and validator. We identify the capabilities required at each step and record their inputs, outputs, dependencies, correctness conditions, and failure cases. This analysis covers domain reasoning and operational requirements, including tool use, file manipulation, record association, state management, and output verification.

We construct alternative steps by changing the objects being processed, input structures, governing rules, or exception handling. We connect compatible steps through data and state dependencies, with upstream results supplying information needed by later steps. The resulting workflow serves a common objective.

For each source-task family, we plan candidate directions with different capability combinations and failure modes. We check coverage within tasks, across each family, and across the collection. These checks cover individual capabilities and their interactions, including field extraction, record association, local calculations, and consistency of the final summary.

Once the task structure is fixed, we specify its inputs, outputs, resource constraints, exception rules, and success conditions. We implement the materials, environment, reference solution, and validator together. Each important instruction is linked to reference behavior and a validation check. Public materials and permitted operations provide the information needed to solve the task, and validation includes alternative correct implementations.

\paragraph{Difficulty adjustment.}
Teacher trials identify tasks whose length or combination of requirements makes successful trajectory collection difficult. Repeated failures trigger checks for environment faults, ambiguous instructions, and validator defects. Infrastructure failures and model errors are recorded separately.

When task complexity continues to prevent successful collection, we split the workflow at meaningful intermediate outputs or capability boundaries. For example, a document-processing workflow can be divided into document extraction, record association and conflict resolution, and calculation and workbook generation. Each downstream task receives the intermediate data needed for its stage and is evaluated on that stage's requirements.

Each resulting task has its own instructions, inputs, environment, and validator. We recheck capability coverage after splitting and retain integrated tasks when cross-stage coordination is an intended requirement. We record the sampling budget and target success rate for each task type and collection configuration.

\paragraph{Construction example.}
Starting from \texttt{financial-document-processor}, we construct a multi-supplier order reconciliation task. The source task requires reading mixed PDF and JPG files, identifying invoices, extracting total and tax amounts, moving files into category-specific directories, and producing a CSV with individual entries and totals.

The new task retains document reading, information extraction, rule following, and tabular output. It introduces relationships among orders, revised orders, and delivery receipts. The solver associates documents with suppliers and orders, selects valid revisions, removes duplicate records, and calculates ordered, delivered, and outstanding quantities. It produces an Excel workbook with \texttt{Summary}, \texttt{Orders}, and \texttt{Exceptions} sheets, together with source references.

For example, supplier A's order 017 requests 100 boxes in version 1 and 120 boxes in version 2. The inputs include a duplicate scan of version 2 and a receipt for 80 delivered boxes. The correct result is 120 ordered, 80 delivered, and 40 outstanding. Supplier B's order 017 requests 50 boxes of another product and is processed separately. Solving this case requires supplier--order matching, version selection, and document deduplication.

Additional rules cover unit conversion, conflicting records, and excess delivery. Unresolved conflicts are recorded separately from normal summaries, and negative outstanding quantities indicate excess delivery. The solver preserves the original documents and links reported results to their sources. These operations maintain order state across multiple documents through association, version management, and reconciliation.

We create new business records and render their documents through SVG into PDF and JPEG files. The implemented task, \texttt{event-orders-v1-20261106}, contains PDF and JPEG files. The reference solution reads these files using PDF text extraction and OCR.

\paragraph{Validation and trajectory collection.}
We validate tasks through static review, reference runs, incorrect implementations, boundary cases, and input transformations. Expected results are maintained on the controlled evaluation side. Validation assertions follow public requirements. We also check that negative cases reach the relevant evaluation logic and fail on the intended semantic error.

For the order reconciliation task, the reference solution passes four input sets, and all 20 negative cases are rejected as expected. These cases cover outdated versions, duplicate deliveries, cross-supplier merging, omitted unit conversion, skipped images, classifying all records as exceptions, fabricated source references, and input tampering. Validation also includes input transformations, a 100-document boundary case, and reference-solution execution through Harbor \citep{harbor2026}. The validator accepts valid presentation changes, and business results remain consistent under transformations that preserve the underlying records.

During agent trials, the solver receives the instructions, public materials, and permitted tools. Reference solutions, hidden tests, and trusted expected results remain outside its initial environment. We retain instructions, tool calls, tool outputs, native trajectories, and evaluation results. Task defects and model errors are recorded separately, and changes to task semantics trigger renewed validation.

At the reporting cutoff, the order reconciliation example had completed engineering validation and was frozen for teacher trials. Teacher performance and training inclusion were pending.

\paragraph{Decontamination.}
We compare the complete source and generated task packages across five dimensions: solution transferability (40\%), goals and deliverables (20\%), input assets (20\%), constraints and evaluation semantics (10\%), and workflow and specialized environment (10\%). Each dimension receives a rating from 0 to 4. We scale the weighted ratings to a score out of 100, with higher scores indicating greater substantive inheritance from the source task.

Reviewers record evidence of inheritance and change before assigning ratings. They inspect instructions, inputs, environments, reference solutions, and validators. Asset review covers file hashes, content structure, and files present in the execution environment. Where needed, source-solution transfer probes identify the interface adaptations and additional processing logic required to solve the new task.

We target scores below 60 for Terminal-Bench variants. Candidates scoring 60 or above are prioritized for changes to their objectives, information relationships, or processing mechanisms. Candidates below 60 are checked for coverage of the intended capabilities. The order reconciliation example receives a score of 45, with evidence recorded for each dimension. Its transfer probe identifies order association, version management, and reconciliation as requirements that the source solution does not implement.

We separately inspect trial trajectories for access to reference answers, hidden tests, or other protected evaluation information. Public inputs and ordinary dependency code are permitted materials. When protected information is obtained and influences later actions, we isolate the affected trajectory. Task provenance, review results, and validation records are linked to the corresponding source and environment versions.

\subsection{Toolathlon}
\label{app:toolathon}

\paragraph{Task construction.}
We construct variants of Toolathlon \citep{toolathlon} tasks by changing their business inputs while retaining information retrieval, cross-file reasoning, and tool-use requirements. We update the instructions, input files, environment initialization, and evaluation together. Baseline runs guide the choice of source tasks and target failure types. Candidates undergo consistency checks, overlap review, trial runs, and trajectory review.

\paragraph{Preserving discovery and reasoning requirements.}
We inspect the source instructions, initialization scripts, loaded inputs, evaluation rules, and execution traces to identify the resources the solver must find, the evidence it must connect, and the decisions it must make. We then revise the inputs while preserving these requirements.

For example, a video-search task provides title and uploader clues that the solver uses to locate the video. A spreadsheet task retains the step of finding the relevant source workbook. File mappings, reference answers, and construction notes remain separate from the public inputs.

\paragraph{Updating inputs and answers together.}
We replace documents and cases, revise tables and receipts, and change people, schedules, or business settings. Each change is carried through the instructions, attachments, initialization scripts, and evaluation. Replacing an interview candidate, for example, involves updating the report text, document metadata, archive entries, reference report, and expected recommendation. Changes to amounts or quantities require recalculating dependent values and checking thresholds, rankings, ties, and exception cases. We trace the initialization code to confirm that the revised inputs are loaded into the solver's environment.

The music-chart task illustrates this process. The source task asks the solver to find a workbook, identify each track's longest consecutive chart run, sort the results, and produce an output table. Variants replace tracks, artists, and weekly chart records. We recompute the reference answers from the revised records and check both entity changes and changes to the underlying chart data.

As a simplified example, a source track appearing in weeks 1, 2, 3, and 5 has a longest run of three weeks, from week 1 to week 3. A replacement track appearing in weeks 2, 3, 5, 6, 7, and 8 has a longest run of four weeks, from week 5 to week 8. The solver reads the new records, identifies gaps, and compares consecutive runs.

\paragraph{Consistency and difficulty checks.}
We derive reference answers independently from the revised public inputs and test incorrect outputs involving wrong entities, missing records, incorrect units, and boundary errors. For the music task, these tests cover omitted weeks, runs joined across gaps, and selection of a shorter run.

Evaluation preserves the required checks, numerical tolerances, and valid alternative formats. For a one-week interval whose format is unspecified, for example, the evaluator accepts both ``week N'' and ``N--N''. Evaluation fixes follow the public requirements and source evidence and are recorded against the task version.

Difficulty review considers input size, evidence distribution, candidate sets, operation dependencies, and key decisions. For selected instances, we also inspect tool operations, request counts, and full context lengths in successful trajectories as supplementary indicators. Environment failures, tool timeouts, and evaluation errors are recorded separately.

\paragraph{Overlap checks and rejection.}
We compare each variant's instructions and business inputs with its source task. Text checks apply Unicode NFKC normalization, lowercase conversion, and whitespace normalization. We tokenize alphanumeric strings and individual Chinese characters, form sets of consecutive eight-token spans, and calculate their intersection, Dice similarity, and coverage of the variant text. A separate check removes HTML tags, normalizes the text, and searches for source paragraphs of at least 100 characters in the variant materials.

File checks use SHA-256 hashes, extractable PDF text, workbook contents, archive entries, and matches on full names, email addresses, and structured business fields. Reviewers classify matches as business content, public facts, shared tool structures, or output examples.

For example, music variants shared an output example workbook with the source task. We retained this file solely as a format specification of column names and interval formats, without any source chart data or benchmark answers. The chart inputs used for calculation had no exact track-name or artist-name matches with the original chart.

In legal-task candidates, the case materials and legal PDFs had been replaced, but a task entry file retained approximately 1,358 characters of the original English instructions. These instructions also appeared in the actual model requests. The review therefore covers attachments, language versions, and the instructions loaded during execution.

Candidates with disallowed reuse of source instructions or business content are revised and checked again before formal trajectory collection. Versions that fail review are excluded. Before training, we recheck task versions and actual model requests. Trajectories containing source content marked for replacement are excluded, and replacement trajectories are collected after the task is revised and checked. Derived trajectories with confirmed source-instruction reuse were removed from training.

\paragraph{Trajectory collection and selection.}
We collect derived-task trajectories using Qwen3.8-Max. Some runs use skills generated by SkillOpt-Lite. The task package is fixed before collection, and skill use is recorded in the sampling configuration. We remove the skill system prompt when exporting training data. Selection considers source-family quotas, task correctness, completeness, and training length.

Runs that receive a passing score undergo further review of tool actions and the final business state. For messaging tasks, for example, we inspect the sending result to verify successful sending to the intended recipients. Trajectories that fail this review are excluded.

We use the target model's tokenizer and chat template to verify that each complete example fits within 262,144 tokens. Conversation and token-sequence hashes are checked for duplicates. Each retained trajectory is linked to its task version, sampling configuration, and review results.

\subsection{WorkspaceBench}
\label{app:worksapce}

We use Workspace-Bench \citep{workspacebench} requests, execution logs, and submitted files to identify capabilities to target in new workspace tasks. We construct user requests and supporting documents, spreadsheets, and other files in new business settings. The tasks cover file retrieval, cross-file matching, reconciliation, and deliverable creation. We validate the requests, inputs, and grading criteria, collect successful trajectories, and remove near-duplicate tasks and their trajectories before training.

\paragraph{Selecting and examining source tasks.}
We select tasks that a stronger model completed but the student failed, together with tasks the student could already complete. This selection targets observed failures while maintaining coverage of existing capabilities.

For each source task, the author receives its request, grading criteria, file dependencies, input-structure summary, and relevant execution records. The author identifies the required deliverable, input types, calculations, and observed failure points. Missing a worksheet motivates coverage across multiple sheets; using an outdated file motivates version selection; inconsistent totals motivate cross-file reconciliation. These observations determine the capabilities retained in the new task.

\paragraph{Designing new tasks.}
The author creates new organizations, people, products, reporting periods, and business settings. Each task retains a comparable type of work, deliverable format, input format, and broad dependency pattern. These patterns include combining sources, comparing versions, matching records across files, and reconciling totals.

Variants from the same source also differ in at least one structural detail, such as the number of files or worksheets, relationships to be checked, output organization, or distracting files. Inputs preserve the work assigned to the solver: multi-source tasks require consolidation, and version-selection tasks require examining the available files and their contents.

\paragraph{Writing user requests.}
Requests describe the work, available inputs, and required deliverables in the new setting. They follow the source's business tone and approximate level of detail. The author specifies required output filenames and formats, while other grading requirements follow from the request and input materials.

After pilot review, we introduced limits on request length and detail. An early revised guideline kept request length within approximately $\pm 40\%$ of the source word count. Requests preserve the source's level of location information: a directory-level reference remains at directory level, leaving worksheet and cell discovery to the solver. Tasks involving analytical judgment leave the relevant calculations and intermediate results for the solver to determine.

\paragraph{Generating inputs and reference answers.}
Each candidate includes a script that generates its input files from scratch, independently of the benchmark files. The script creates entities, dates, values, fields, and file contents consistent with the new request, together with the relationships needed to solve it. Inputs may include multiple worksheets, merged headers, notes, duplicate records, inconsistent names, older versions, and distracting files.

Generators use fixed random seeds and explicit dates, and fix document timestamps where supported. An input manifest records each file's stored location and workspace destination. Numerical reference values are computed from the generated data.

For example, a source task might require matching departmental records to a staff roster and writing an annual report. A variant could request a quarterly report for another organization, using newly generated records and a new roster with naming differences across files. The solver matches records, reconciles reporting conventions, and calculates totals from the new inputs.

\paragraph{Checking grading criteria and solvability.}
We check that the request specifies the task and that the inputs support the required results. Each grading criterion assesses one fact or decision, and numerical criteria use reference values computed from the inputs.

Reviewers check each criterion against the request and materials. When output placement is unspecified, a correct value in either the report body or a table satisfies the criterion. Criteria also accept supported alternative calculation conventions and recommendations. Conflicts among requests, inputs, and criteria are revised and recorded before the task version is accepted.

\paragraph{Packaging, validation, and review.}
Each task package contains the request and metadata, input-generation script, generated files, reference answers, and notes on retained capabilities, changes, and known difficulties. Mechanical checks cover schema validity, file readability, input manifests, workspace placement, and support for reference values. We run generators more than once in fresh directories and compare their metadata, reference answers, and input contents. We also reproduce reference values from the generated inputs.

Review procedures developed across batches. Early candidates underwent coordinator review, pilot calibration, and revision. Later batches added an independent model review in a separate call from the author. This process retained rejected versions, allowed at most three author versions per candidate, and linked accepted packages to file hashes and review records. Accepted task versions were frozen for trajectory collection.

\paragraph{Grouping tasks and writing procedural guidance.}
We group derived tasks by their required solution steps. For example, tasks that involve reading several worksheets, putting figures on a common basis, and reconciling totals share a procedural group. Each task has its own files and data.

For selected groups, SkillOpt-Lite writes a shared procedural skill used during trajectory collection. A worksheet-processing skill might direct the solver to locate relevant sheets, check reporting conventions, and reconcile totals against source files. The guidance covers reusable procedures, while task-specific answers are obtained from each task's inputs.

\paragraph{Solving tasks and selecting trajectories.}
The solver reads files, calls tools, performs calculations, and creates the requested deliverables in the workspace. Guided runs also receive the procedural skill. Reference answers and grading feedback remain outside the solver context.

We retain runs that complete normally, pass all applicable grading criteria, and support faithful export. Revisions to grading criteria require a recorded justification grounded in the request or inputs. Retained trajectories preserve the model responses, tool calls, and tool results produced during execution.

\paragraph{Exporting trajectories.}
During export, we remove the explicit skill text and mask the training loss on assistant turns that directly refer to it. System messages, user messages, and tool results remain as context without supervised loss. Eligible assistant content provides the training targets.

Runs that use context compaction are split at their actual context boundaries. Segment lengths are measured using the corresponding tokenizer and chat template, and segments longer than 53,248 tokens are discarded in full. Evaluation uses standard task inputs without the additional procedural guidance.

\paragraph{Automated overlap checks.}
We compare synthetic requests, grading criteria, filenames, and input contents against the benchmark. Early checks covered Lite100. Later checks extended to Full388 and applied the same comparison to archived candidates.

Text checks use word-level 5-gram Jaccard similarity for requests and word-level 4-gram Jaccard similarity for grading items, with thresholds of $0.20$ and $0.50$, respectively. File checks examine filenames and file bytes.

A subsequent audit adds normalized request matching, input-file SHA-256 hashes, Office/ZIP content comparisons after removing property metadata, and exact and approximate comparisons of extractable text. No request pair exceeds the 5-gram threshold of $0.20$, and no grading-item pair exceeds the 4-gram threshold of $0.50$. These automated checks are followed by structural review of selected candidates.

\paragraph{Structural review and removal.}
We manually compare selected candidates with their source tasks using requests, grading items, input organization, and workflows. Review focuses on combinations of source-specific structures and requirements retained in the variants.

For example, variants of source task 222 change automotive sales to equipment shipments, using different brands, regions, units, years, and values. They retain four workbooks, eight field categories, eighteen semiannual records, product stages, and closely matching workflows and grading layouts.

Source-file counting variants retain the same four programming languages, 527 input files, and a Markdown summary requirement. One also retains the source task's total of 516 files across the four languages. A BibTeX-merging variant changes the references, topic, and filenames while retaining five input files and an output-size requirement exceeding 2,000 bytes.

The structural review identifies high-overlap variants. We remove those tasks and all associated trajectories.

\paragraph{Final training set.}
The training set uses trajectories from synthetic tasks that pass the overlap review.

\section{Single-GPU Output Throughput and KV-Cache Capacity}
\label{app:mxfp4-cache}

\begin{figure}[!htbp]
    \centering
    \includegraphics[width=\linewidth]{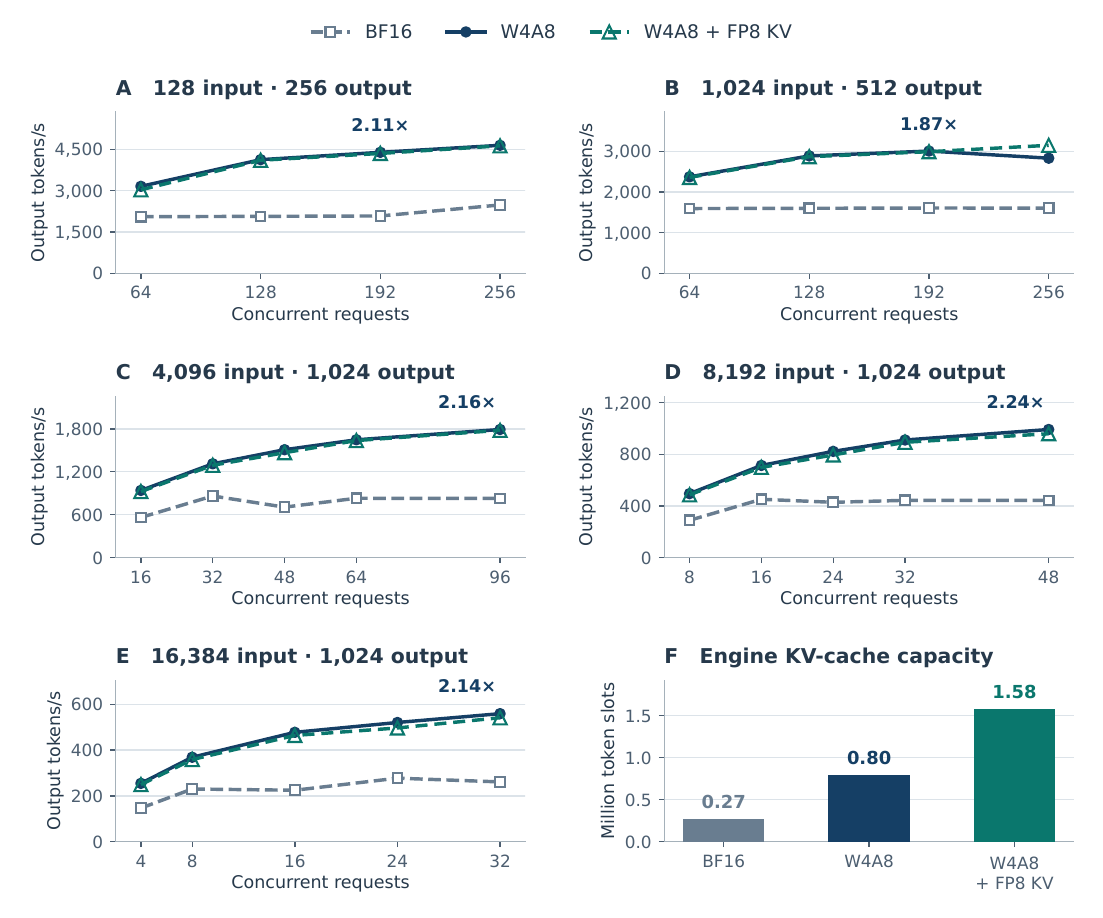}
    \caption{Single-GPU serving. A--E show batch output throughput. Labels mark each workload's largest W4A8/BF16 throughput ratio. Across all 23 settings the ratios range from $1.49\times$ to $2.24\times$. F shows total KV-cache capacity across concurrent sequences.}
    \label{fig:mxfp4-cache-sweep}
\end{figure}

We compare BF16, W4A8, and W4A8 with an FP8 KV cache on one 80\,GB GPU across five combinations of prompt and output length (\cref{fig:mxfp4-cache-sweep}). Each configuration uses a 90\% GPU memory budget and supports up to 256 active sequences. We enable CUDA graphs and disable prefix caching. For each point, we time a single batch from submission until every request finishes generating its prescribed output.

\para{Throughput across workloads.}
For 1,024-token outputs, we test up to 96 concurrent requests with 4K prompts, 48 with 8K prompts, and 32 with 16K prompts. At these concurrency levels, W4A8 delivers $2.14$--$2.24\times$ BF16 throughput. W4A8 with an FP8 KV cache delivers $2.07$--$2.17\times$ BF16 throughput. BF16 incurs eight, four, and two scheduler preemptions in the three batches, respectively. Both W4A8 configurations finish without preemption.

\para{KV-cache capacity.}
The BF16 KV cache occupies 16.53\,GiB and holds 267,573 tokens across requests. The smaller W4A8 weights leave about 49.3\,GiB for the cache, enough for 798,841 tokens. Using FP8 for the cache fits 1,578,996 tokens in the same space, nearly twice the W4A8 capacity and $5.90\times$ that of BF16.

\FloatBarrier

\end{document}